\documentclass[11pt,letterpaper]{article}

\usepackage[T1]{fontenc}
\usepackage[utf8]{inputenc}
\usepackage[margin=1in]{geometry}
\usepackage{lmodern}
\usepackage{microtype}
\usepackage{amsmath,amssymb,amsthm,mathtools}
\usepackage{graphicx}
\usepackage{booktabs}
\usepackage{enumitem}

\usepackage{lipsum}
\usepackage[numbers,sort&compress]{natbib}
\usepackage{xcolor}
\usepackage{url}
\usepackage[colorlinks=true,
            linkcolor=purple,
            citecolor=blue,
            urlcolor=purple]{hyperref}
\usepackage[nameinlink,noabbrev]{cleveref}
\usepackage{algorithm}
\usepackage{algorithmic}
\usepackage{subcaption}

\newif\ifdraft
\drafttrue

\newcommand{\keywords}[1]{\par\noindent\textbf{Keywords:} #1}

\newcommand{\best}[1]{\textcolor{blue}{\ensuremath{\mathbf{#1}}}}
\newcommand{\second}[1]{\textcolor{purple}{\ensuremath{\mathbf{#1}}}}
\newcommand{\third}[1]{\textcolor{teal}{\ensuremath{\mathbf{#1}}}}

\newcommand{\meanstd}[2]{%
  \ensuremath{#1}{\scriptsize\ensuremath{\pm #2}}%
}

\newtheorem{theorem}{Theorem}[section]
\newtheorem{proposition}[theorem]{Proposition}

\theoremstyle{definition}

\theoremstyle{remark}

\newcommand{\V}{\mathcal{V}}
\newcommand{\G}{\mathcal{G}}
\newcommand{\X}{\mathcal{X}}
\newcommand{\E}{\mathcal{E}}

\newcommand{\W}{\mathcal{W}}

\DeclareMathOperator{\im}{im}

\newcommand{\bestmeanstd}[2]{%
  \ensuremath{\mathbf{#1}}\,{\scriptsize$\pm\,#2$}}

\title{Multiparameter Persistent Topological Laplacians for Drug Discovery}
\author{Md Joshem Uddin\thanks{Department of Mathematics, University of Georgia, Athens, USA. Email: \texttt{mdjoshem.uddin@uga.edu}.}, Kaiyue He\thanks{Department of Mathematics, University of Georgia, Athens, USA. Email: \texttt{kaiyue.he@uga.edu}.},  and Guo-Wei Wei\thanks{Department of Mathematics, University of Georgia, Athens, USA. Corresponding author,  Email: \texttt{guowei.wei@uga.edu}.}
}

\begin{document}
\maketitle

\begin{abstract}
Drug discovery benefits from computational methods that connect
molecular structure with target binding, biological activity, and
safety-related properties to support compound screening and
prioritization. Topological methods have demonstrated utility for
these tasks. However, many existing approaches rely on
single-parameter filtrations, which impose a single ordering on
the data and can limit the joint exploration of complementary
molecular attributes. We develop a multiparameter persistent
topological Laplacian (MPTL) framework that integrates complementary
attributes through a multiparameter filtration to construct molecular
fingerprints. These fingerprints combine harmonic information with
non-harmonic spectral summaries and can be paired with conventional
machine learning models. We evaluate MPTL on protein--ligand
binding-affinity prediction using CASF-2007, CASF-2013, and CASF-2016
and on molecular classification tasks relevant to drug discovery
using six Open Graph Benchmark (OGB) datasets. MPTL achieves Pearson
correlations of 0.826, 0.788, and 0.834 on the three CASF benchmarks,
respectively. Among the selected external baselines, it achieves
the highest mean ROC-AUC on three of six classification datasets,
the lowest average deviation from the best result per dataset,
and the lowest average rank. Ablation studies show consistent
benefits from multiparameter filtrations and additional gains
from non-harmonic features on most evaluated datasets.
\end{abstract}


\section{Introduction}\label{sec:introduction}
  Drug discovery is a lengthy and costly process in which identifying and optimizing candidate compounds with desirable efficacy and safety profiles remains a major bottleneck. Computational approaches can accelerate this process by screening large chemical libraries, predicting the behavior of candidate molecules, and prioritizing compounds for experimental validation~\citep{wu2018moleculenet,yang2019analyzing}. Central to these approaches is molecular representation learning, which connects molecular structure with physicochemical properties, biological activity, and target interactions. Two key prediction tasks in this setting are molecular property prediction, which estimates properties relevant to drug-likeness, pharmacokinetics, and toxicity, and protein--ligand binding-affinity prediction, which estimates the strength of interaction between a candidate compound and its protein target and thus informs hit identification and lead optimization. Machine-learning and deep-learning methods have achieved promising results on these tasks by using molecular fingerprints, graph representations, and three-dimensional structural information~\citep{gilmer2017neural,stepniewska2018development}. Nevertheless, constructing representations that capture complementary aspects of molecular connectivity, chemical composition, and protein--ligand interaction structure across multiple scales remains an important challenge for reliable drug discovery analysis. Standard message-passing models primarily aggregate information through local graph neighborhoods and have limitations in distinguishing certain structural patterns~\citep{bodnar2021weisfeiler}. Their learned representations also do not necessarily provide explicit descriptions of connected components, loops, and cavities, such as those formed in binding pockets, or how these structures change with interaction scale. These challenges motivate topological data analysis (TDA) as a complementary approach for constructing interpretable molecular and complex-level representations with mathematically defined structural features for drug discovery.

One of the key approaches in TDA is persistent homology (PH) \citep{carlsson2009theory}, which tracks the appearance and disappearance of topological features, including connected components, loops, and cavities, as a filtration parameter varies. These features are recorded as birth--death pairs in a persistence diagram (PD), providing a multiscale description of structural organization. To integrate persistence information into representation learning, several vectorization methods have been introduced, including persistence landscapes~\citep{bubenik2015statistical} and persistence images~\citep{adams2017persistence}, which transform persistence diagrams into functional and finite-dimensional representations, respectively. 
In molecular applications, such topological descriptors can be incorporated into machine-learning (ML) or deep-learning models \citep{cang2017topologynet}. For example, element-specific persistent homology, combined with deep learning, has demonstrated the effectiveness of topological representations for protein--ligand binding-affinity and protein-stability prediction~\citep{cang2018integration,chen2024multiscale}. 
These studies establish topological representations as useful molecular descriptors  \citep{wee2025review}.

However, these homological descriptors cannot capture all the information available from a filtered structure because PH is insensitive to geometric or connectivity changes during the filtration that do not alter the homology group. Combinatorial Laplacians extend graph Laplacians to simplicial complexes and connect spectral analysis with topology~\citep{horak2013spectra}. Their kernels encode homological information, whereas their positive eigenvalues contain additional information about the underlying complex. Building on this connection, persistent spectral graph theory and persistent combinatorial Laplacians (PCLs) were introduced to combine harmonic information with non-harmonic spectral descriptors across filtration scales~\citep{wang2020persistent}. 
This approach offers a spectral approach that combines homological information with additional spectral descriptors for data. For the corresponding persistent Laplacian construction, the multiplicity of the zero eigenvalue equals the associated persistent Betti number, whereas the positive spectrum provides complementary information not detectable by PH~\citep{wei2025persistent,wang2020persistent}. 
This distinction has practical relevance: persistent spectral embeddings outperformed persistent-homology embeddings in nearly all protein-engineering datasets and training sizes examined by Qiu et al.~\citep{qiu2023persistent}.

Computational algorithms for PCLs have been developed~\citep{wang2021hermes,memoli2022persistent}. The stability properties of PCLs have been studied~\citep{liu2023algebraic}. Related developments include persistent sheaf Laplacians \citep{wei2025persistent2} and multidimensional persistent sheaf Laplacians for image analysis, which aggregate representations across filtration scales and multiple reduced embedding dimensions~\citep{wang2026multidimensional}.
 A survey of various persistent topological Laplacian (PTL) formulations and their applications was given in Ref.~\citep{wei2025persistent}.


The effectiveness of topological descriptors extracted by either approach depends strongly on the choice of filtration. A single filtration parameter imposes one ordering on the structure, which may emphasize one aspect of the data while obscuring others. Molecular systems involve several interacting sources of information, including connectivity, interaction scale, and chemical attributes. Incorporating multiple parameters into the filtration process can therefore provide richer topological descriptors.

Multiparameter persistent homology (MPH) allows several filtration parameters to vary jointly, enabling their combined effects to be examined over a partially ordered parameter domain~\citep{botnan2022introduction,uddin2026mpgrid}. Early biomolecular applications explored multidimensional persistence through constructions incorporating multiple scales and other biomolecular variables~\citep{xia2015multidimensional}. However, general multiparameter persistence modules do not admit a complete barcode description analogous to one-parameter persistence, complicating their representation and computation~\citep{carlsson2009theory}. Learning methods therefore rely on selected invariants, restrictions, or summaries. These include stable kernels constructed by integrating one-parameter kernels over linear restrictions~\citep{corbet2019kernel} and stable vectorizations based on signed barcodes interpreted as measures~\citep{loiseaux2023stable}. Beyond molecular applications, MP-Grid uses multiparameter persistent homology (MPH) to capture complementary electrical attributes for power-grid outage detection~\citep{uddin2026mpgrid}. These developments demonstrate the value of jointly analyzing multiple structural attributes, while leaving room to investigate complementary spectral information.

Combining multiparameter filtrations with spectral representations provides a natural direction for developing richer molecular representations. In this work, we develop a multiparameter persistent topological Laplacian (MPTL) framework for molecular representation learning. The framework integrates complementary filtration functions and incorporates both harmonic and non-harmonic spectral descriptors to represent structural variation across a multiparameter domain. Specifically, we construct molecular fingerprints by combining topological and Laplacian spectral summaries evaluated over a multiparameter filtration grid. We distinguish these gridwise descriptors from persistent Laplacian operators defined explicitly for inclusions between filtration levels. 

We evaluate this approach on protein--ligand binding-affinity
prediction using the CASF-2007, CASF-2013, and CASF-2016 benchmarks.
We also consider six molecular graph classification datasets
from the Open Graph Benchmark (OGB): SIDER, ClinTox, BACE, BBBP,
ToxCast, and Tox21~\citep{hu2020open}. These datasets address
prediction tasks relevant to drug discovery, including adverse
drug reactions, clinical-trial toxicity and approval status,
blood--brain barrier permeability, activity in toxicological
assays, and inhibition of human $\beta$-secretase 1 (BACE-1). 
Comparisons among PH, PTL, MPH, and MPTL examine the contributions of additional filtration parameters and spectral information. Together, these experiments assess when combining multiparameter and spectral descriptions benefits molecular prediction across interaction-based and molecular graph representations.

\paragraph{Our main contributions are as follows}
\begin{itemize}
    \item We develop an MPTL-based representation framework that combines complementary filtration parameters with topological and spectral information for molecular learning.

    \item We evaluate the framework across protein--ligand binding-affinity prediction and molecular property prediction, covering both interaction-based and molecular graph representations.

    \item We compare PH, PTL, MPH, and MPTL to examine the roles of multiparameter filtrations and Laplacian spectral descriptors.
\end{itemize}

\paragraph{Paper organization}
\Cref{sec:preliminaries} introduces the mathematical background.
\Cref{sec:methodology} presents the proposed MPTL framework
and its theoretical analysis.
\Cref{sec:experiments} describes the experimental setup,
and presents and discusses the results.
Finally, \Cref{sec:conclusion} concludes the paper
and outlines directions for future research.

\section{Mathematical Preliminaries}\label{sec:preliminaries}

\subsection{Simplicial Complexes and Homology}
\label{sec:simplicial_homology}

A simplicial complex provides a mathematical representation of
vertices, edges, and higher-order interactions. Let $V$ be a finite
vertex set. An abstract simplicial complex $K$ is a collection of
nonempty subsets of $V$ that is closed under taking nonempty subsets:
if $\sigma \in K$ and $\emptyset \neq \tau \subseteq \sigma$, then
$\tau \in K$. A simplex containing $q+1$ vertices is called a
$q$-simplex and has dimension $q$. In particular, vertices, edges,
and filled triangles are simplices of dimensions zero, one, and
two, respectively.

\paragraph{Oriented simplices and chain spaces}
An orientation of a $q$-simplex is an ordering of its vertices,
considered equivalent under even permutations. We write an oriented
simplex as $[v_0,\ldots,v_q]$; an odd permutation reverses its sign.
We fix a total ordering of the vertices and use the induced
orientation for each simplex. Throughout the mathematical
development, we use real coefficients. The space of $q$-chains is
the real vector space
\begin{equation}
C_q(K;\mathbb{R})
=
\left\{
\sum_{\sigma \in K_q} a_\sigma \sigma
\,:\,
a_\sigma \in \mathbb{R}
\right\},
\end{equation}
where $K_q$ denotes the set of $q$-simplices with the chosen
orientations. We equip this space with the standard inner product
that makes these oriented simplices an orthonormal basis:
\begin{equation}
\left\langle
\sum_{\sigma \in K_q} a_\sigma \sigma,\,
\sum_{\sigma \in K_q} b_\sigma \sigma
\right\rangle_q
=
\sum_{\sigma \in K_q} a_\sigma b_\sigma.
\label{eq:chain_inner_product}
\end{equation}
This inner product also specifies the adjoints of the boundary
operators used in the Laplacian constructions.

\paragraph{Boundary maps, cycles, and boundaries}
For $q \geq 1$, the boundary map
$\partial_q:C_q(K;\mathbb{R})\rightarrow C_{q-1}(K;\mathbb{R})$
is defined on an oriented simplex by
\begin{equation}
\partial_q[v_0,\ldots,v_q]
=
\sum_{i=0}^{q}
(-1)^i
[v_0,\ldots,\widehat{v_i},\ldots,v_q],
\label{eq:simplicial_boundary}
\end{equation}
and extended linearly to all chains. Here, $\widehat{v_i}$ indicates
that $v_i$ is omitted. We use ordinary, unreduced homology, setting
$C_{-1}(K;\mathbb{R})=\{0\}$ and $\partial_0=0$.
The boundary maps satisfy
\begin{equation}
\partial_q\circ\partial_{q+1}=0,
\end{equation}
meaning that the boundary of a boundary is zero. The spaces of
$q$-cycles and $q$-boundaries are therefore
\begin{equation}
Z_q(K;\mathbb{R})=\ker\partial_q,
\qquad
B_q(K;\mathbb{R})=\operatorname{im}\partial_{q+1},
\end{equation}
with $B_q(K;\mathbb{R})\subseteq Z_q(K;\mathbb{R})$.
A cycle is thus a chain with zero boundary, whereas a boundary is
a cycle obtained as the boundary of a higher-dimensional chain.

\paragraph{Homology and Betti numbers}
The $q$th homology group, which is a vector space over
$\mathbb{R}$ in our setting, is the quotient
\begin{equation}
H_q(K;\mathbb{R})
=
Z_q(K;\mathbb{R})/B_q(K;\mathbb{R})=\ker\partial_q/\im\partial_{q+1}.
\label{eq:simplicial_homology}
\end{equation}
Two cycles represent the same homology class when their difference
is a boundary. Consequently, homology identifies cycles that do
not bound higher-dimensional chains. The corresponding Betti
number is
\begin{equation}
\beta_q(K)
=
\dim H_q(K;\mathbb{R})
=
\dim\ker\partial_q
-
\operatorname{rank}\partial_{q+1}.
\label{eq:betti_number}
\end{equation}
In particular, $\beta_0$ counts connected components, $\beta_1$
counts independent loops, and $\beta_2$ counts independent
two-dimensional classes, commonly interpreted as enclosed
voids. These quantities form the topological foundation for
the filtration-based representations developed in the following
sections.

\subsection{Combinatorial Laplacian}
\label{sec:combinatorial_hodge_laplacian}

The combinatorial Laplacian connects the homology of a
simplicial complex with its spectral structure. Let $K$ be a finite
simplicial complex, and equip each real chain space
$C_q(K;\mathbb{R})$ with the inner product defined in equation~\ref{eq:chain_inner_product}. 
The adjoint of the boundary
map $\partial_q$ is the linear operator
$\partial_q^{*}:C_{q-1}(K;\mathbb{R})
\rightarrow C_q(K;\mathbb{R})$ satisfying
\begin{equation}
\langle \partial_q x,y\rangle_{q-1}
=
\langle x,\partial_q^{*}y\rangle_q.
\end{equation}
The ordinary $q$th combinatorial Laplacian is
\begin{equation}
L_q
=
\underbrace{\partial_{q+1}\partial_{q+1}^{*}}_{L_q^{\mathrm{up}}}
+
\underbrace{\partial_q^{*}\partial_q}_{L_q^{\mathrm{down}}},
\end{equation}
where $L_q^{\mathrm{up}}$ and $L_q^{\mathrm{down}}$ are the upper
and lower Laplacians, respectively. These operators describe
relationships between $q$-simplices through their
$(q+1)$-dimensional cofaces and $(q-1)$-dimensional faces.

With oriented simplices as orthonormal bases, let $B_q$ denote
the matrix representation of $\partial_q$. The adjoint is then
represented by $B_q^{\mathsf T}$, giving
\begin{equation}
\label{eq:ordinary-laplacian}
L_q
=
B_{q+1}B_{q+1}^{\mathsf T}
+
B_q^{\mathsf T}B_q.
\end{equation}
In dimension zero, the lower term vanishes, and
$L_0=B_1B_1^{\mathsf T}$ is the usual unweighted graph Laplacian
of the one-skeleton of $K$. In dimension one,
\begin{equation}
L_1
=
B_2B_2^{\mathsf T}
+
B_1^{\mathsf T}B_1,
\end{equation}
which incorporates both triangle--edge and edge--vertex
incidence information.

The operator $L_q$ is symmetric and positive semidefinite.
Indeed, for any $x\in C_q(K;\mathbb{R})$,
\begin{equation}
\langle x,L_qx\rangle_q
=
\|\partial_{q+1}^{*}x\|_{q+1}^{2}
+
\|\partial_qx\|_{q-1}^{2}
\geq 0,
\end{equation}
with the second term understood to be zero when $q=0$.
Consequently,
\begin{equation}
\ker L_q
=
\ker\partial_q
\cap
\ker\partial_{q+1}^{*}.
\end{equation}
Elements of this kernel are called harmonic $q$-chains.
The finite-dimensional Hodge decomposition gives the orthogonal
direct sum
\begin{equation}
C_q(K;\mathbb{R})
=
\operatorname{im}\partial_{q+1}
\;\oplus\;
\ker L_q
\;\oplus\;
\operatorname{im}\partial_q^{*}.
\end{equation}
Each homology class therefore has a unique harmonic
representative, yielding
\begin{equation}
\ker L_q \cong H_q(K;\mathbb{R}),
\qquad
\dim\ker L_q=\beta_q(K).
\label{eq:hodge_betti}
\end{equation}
Thus, the multiplicity of the zero eigenvalue recovers the
$q$th Betti number. The positive eigenvalues provide additional
spectral information about the incidence structure that is not
determined by Betti numbers alone.


\section{Methodology}
\label{sec:methodology}

\subsection{Problem Formulation}
\label{sec:framework_overview}

Let $\mathcal{D}=\{(X_i,y_i)\}_{i=1}^{N}$ denote a collection
of molecular inputs, $X_i$ and their associated targets $y_i$. For molecular
property prediction, $X_i$ is represented as an attributed
molecular graph $\G_i=(\V_i,\E_i,\X_i,\W_i)$,
where vertices represent atoms and edges represent chemical
bonds. For binding-affinity prediction, $X_i$ is a
protein--ligand complex with atomic coordinates and element
labels, from which we construct element-specific interaction
graphs. The target $y_i$ is a real-valued property or affinity
score for regression task, and a binary label or vector of binary
labels for single-task or multitask classification, respectively.

Each input is mapped to a fixed-length fingerprint
$\Phi(X_i)\in\mathbb{R}^{d}$ using multiparameter topological Laplacian summaries evaluated on a finite
parameter grid. A downstream predictor $h_\theta$ then produces
\begin{equation}
\widehat{y}_i=h_\theta\!\left(\Phi(X_i)\right).
\end{equation}
We use simple machine-learning predictors for the downstream
prediction tasks. These predictors allow us to examine the
utility of the representation without introducing a specialized
deep-learning architecture. The fingerprint is computed
independently of the supervised training objective; any
statistics used to define its shared parameter grid are fitted
using training inputs only.

\subsection{Multiparameter Filtration Construction}
\label{sec:multifiltration}

Let $\G=(\V,\E,\X,\W)$ be an attributed molecular graph,
where $\V$ is the node set, $\E$ is the edge set, $\W$ is the edge weight, and
$\X$ contains the node attributes. We associate each
node and edge with a scalar value through two functions,
\begin{equation}
f:\V\rightarrow\mathbb{R},
\qquad
g:\E\rightarrow\mathbb{R}.
\end{equation}
The node function $f$ describes a chemical attribute or
structural property of each node, while the edge function
$g$ describes a bond or interaction attribute. These
functions are computed once for each graph and remain
fixed throughout the filtration.

A single-parameter filtration is a nested family of
simplicial complexes $\{K_t\}_{t\in\mathbb{R}}$
satisfying $K_s\subseteq K_t$ whenever $s\leq t$.
Given a fixed simplicial complex, a scalar function
$h$ on its simplices defines a sublevel filtration
through $K_t=\{\sigma:h(\sigma)\leq t\}$, provided
$h(\tau)\leq h(\sigma)$ whenever $\tau$ is a face
of $\sigma$. Here, simplices enter as the threshold
increases.

We extend this construction to two parameters by varying
the node and edge thresholds independently. Let
$K=\operatorname{Cl}_{\leq 2}(\G)$ denote the
two-dimensional skeleton of the clique complex of $\G$.
For each simplex $\sigma\in K$, define
\begin{equation}
F_1(\sigma)=\max_{v\in\sigma}f(v),
\qquad
F_2(\sigma)=
\max_{\substack{e\subseteq\sigma\\e\in\E}}g(e),
\label{eq:simplex_bigrade}
\end{equation}
where $F_2(\{v\})=-\infty$ for vertices, so their
inclusion is independent of the edge threshold.
These simplex values are determined entirely by the
original node and edge functions. At a threshold
pair $(s,t)$, the complex is
\begin{equation}
K_{s,t}
=
\{\sigma\in K:F_1(\sigma)\leq s,\;F_2(\sigma)\leq t\}.
\label{eq:general_bifiltration}
\end{equation}
Thus, a vertex is included when $f(v)\leq s$,
an edge is included when both endpoints satisfy the
node threshold and $g(e)\leq t$, and a triangle is
included when all its vertices and edges satisfy
their respective thresholds. Vertices and edges
may therefore enter before the triangles containing them.

The construction ensures that every face of an included
simplex is also included, so each $K_{s,t}$ is a valid
simplicial complex. Increasing either threshold preserves
all previously admitted nodes, edges, and triangles.
Consequently,
\begin{equation}
s\leq s'
\quad\text{and}\quad
t\leq t'
\quad\Longrightarrow\quad
K_{s,t}\subseteq K_{s',t'}.
\label{eq:bifiltration-inclusion}
\end{equation}
We write $(s,t)\preceq(s',t')$ for this coordinatewise
ordering. The resulting family
$\{K_{s,t}\}_{(s,t)\in\mathbb{R}^2}$ is called a
bifiltration.

\paragraph{The $m\times n$ inclusion structure}
We choose node thresholds $s_1<\cdots<s_m$ and
edge thresholds $t_1<\cdots<t_n$.
Writing $K_{ij}=K_{s_i,t_j}$, the sampled bifiltration
forms the following inclusion diagram:
\begin{equation}
\begin{array}{ccccc}
K_{11} & \hookrightarrow & K_{12} & \cdots & K_{1n}\\
\big\downarrow && \big\downarrow && \big\downarrow\\
K_{21} & \hookrightarrow & K_{22} & \cdots & K_{2n}\\
\vdots && \vdots && \vdots\\
K_{m1} & \hookrightarrow & K_{m2} & \cdots & K_{mn}
\end{array}
\label{eq:grid_inclusions}
\end{equation}
The horizontal and vertical inclusion maps are
\begin{equation}
h_{ij}:K_{ij}\hookrightarrow K_{i,j+1},
\qquad
v_{ij}:K_{ij}\hookrightarrow K_{i+1,j},
\end{equation}
whenever the corresponding neighboring grid cell exists.
Each elementary square commutes:
\begin{equation}
v_{i,j+1}\circ h_{ij}
=
h_{i+1,j}\circ v_{ij},
\qquad
1\leq i<m,\quad 1\leq j<n.
\label{eq:commuting_grid}
\end{equation}
In other words, increasing the node and edge thresholds
in either order gives the same inclusion into the
final complex. Consequently, for $i\leq k$ and
$j\leq\ell$, the inclusion
$\iota_{ij}^{k\ell}:K_{ij}\hookrightarrow K_{k\ell}$
does not depend on the chosen monotone grid path.
These inclusions induce chain maps and homology maps
\begin{equation}
(\iota_{ij}^{k\ell})_*:
H_q(K_{ij};\mathbb{R})
\longrightarrow H_q(K_{k\ell};\mathbb{R}),
\end{equation}
with the same composition and commutativity properties.
The resulting collection of vector spaces and maps
forms a sampled two-parameter persistence
module~\citep{carlsson2009theory}.

A superlevel filtration can be expressed in the same
framework by replacing the corresponding filtration
function with its negative and reversing the original
threshold order. The two filtration axes may have
different units and numerical ranges. Their functions,
thresholds, and grid resolutions are specified in implementation details~\Cref{subsec:baselines_implementation}.

\subsection{Multiparameter Topological Laplacian}
\label{sec:mptl_operator}

The combinatorial Laplacian of $K_{\mathbf a}$ describes the complex at a single threshold pair. It does not record which homology classes of
$K_{\mathbf a}$ are still present after the thresholds are raised to
$\mathbf b$. For one filtration parameter, Wang, Nguyen and Wei
\cite{wang2020persistent} addressed this by attaching a Laplacian to a pair of
complexes $K \subseteq L$. Their construction uses only the inclusion, so
it applies to every comparable pair in the bifiltration of
Section~\ref{sec:multifiltration}. In this section we define the resulting
family of operators and recall the properties we use.

We first describe the persistent Laplacian associated with
two comparable complexes in the bifiltration, then explain
the gridwise operators used in our representation.
Let $\mathbf a=(s,t)$ and $\mathbf b=(s',t')$ satisfy
$\mathbf a\preceq\mathbf b$, meaning that $s\leq s'$
and $t\leq t'$. Following Section~\ref{sec:multifiltration},
write
\begin{equation}
K_{\mathbf a}=K_{s,t},
\qquad
K_{\mathbf b}=K_{s',t'}.
\end{equation}
Then $K_{\mathbf a}\subseteq K_{\mathbf b}$.
For each dimension $q$, we use the shorthand
\begin{equation}
C_q^{\mathbf a}=C_q(K_{\mathbf a};\mathbb R),
\qquad
C_q^{\mathbf b}=C_q(K_{\mathbf b};\mathbb R).
\end{equation}
Using the consistent simplex orientations fixed in the
preliminaries, we identify $C_q^{\mathbf a}$ with a
subspace of $C_q^{\mathbf b}$ by assigning zero
coefficients to simplices absent from $K_{\mathbf a}$.
Let
$\partial_q^{\mathbf a}:C_q^{\mathbf a}
\rightarrow C_{q-1}^{\mathbf a}$
denote the boundary map of $K_{\mathbf a}$.

Define
\begin{equation}
C_{q+1}^{\boldsymbol{a},\boldsymbol{b}}
=
\left\{
c\in C_{q+1}^{\boldsymbol{b}}:
\partial_{q+1}^{\boldsymbol{b}}c
\in C_q^{\boldsymbol{a}}
\right\},
\end{equation}
and the restricted boundary
\begin{equation}
\partial_{q+1}^{\boldsymbol{a},\boldsymbol{b}}:
C_{q+1}^{\boldsymbol{a},\boldsymbol{b}}
\longrightarrow C_q^{\boldsymbol{a}},
\qquad
c\longmapsto\partial_{q+1}^{\boldsymbol{b}}c.
\end{equation}
All chain spaces have oriented simplices as orthonormal
bases, and the restricted domain inherits its inner product
from $C_{q+1}^{\boldsymbol{b}}$.
The adjoint of the restricted boundary therefore maps
$C_q^{\boldsymbol{a}}$ into
$C_{q+1}^{\boldsymbol{a},\boldsymbol{b}}$.

The inclusion-based persistent Laplacian is
\begin{equation}
L_q^{\boldsymbol{a},\boldsymbol{b}}
=
\partial_{q+1}^{\boldsymbol{a},\boldsymbol{b}}
\left(
\partial_{q+1}^{\boldsymbol{a},\boldsymbol{b}}
\right)^*
+
\left(\partial_q^{\boldsymbol{a}}\right)^*
\partial_q^{\boldsymbol{a}},
\label{eq:pair_mptl}
\end{equation}

an endomorphism of $C_q^{\boldsymbol{a}}$.
This applies the established persistent Laplacian
construction to comparable complexes in the bifiltration
\citep{wang2020persistent,memoli2022persistent}.

We call the family $\{L_q^{\mathbf a,\mathbf b}\}_{\mathbf a \preceq \mathbf b}$ the multiparameter persistent Laplacian of the bifiltration. If $\mathbf a$ and $\mathbf b$ are incomparable, no operator is defined.

\begin{proposition}[Persistent harmonic correspondence]
\label{prop:persistent_harmonic}
For every comparable pair
$\boldsymbol{a}\preceq\boldsymbol{b}$,
$L_q^{\boldsymbol{a},\boldsymbol{b}}$ is symmetric positive
semidefinite, and
\begin{equation}
\dim\ker L_q^{\boldsymbol{a},\boldsymbol{b}}
=
\dim\operatorname{im}
\left[
H_q(K_{\boldsymbol{a}};\mathbb{R})
\longrightarrow H_q(K_{\boldsymbol{b}};\mathbb{R})
\right].
\end{equation}
\end{proposition}

\begin{proof}
The proof follows from \cite[Theorem 2.7]{memoli2022persistent} applied to $K_{\mathbf a} \subseteq K_{\mathbf b}$.

\end{proof}
Thus the nullities $\dim\ker L_q^{\mathbf a,\mathbf b}$ are the values of the rank invariant of the persistence module $\{H_q(K_{\mathbf a};\mathbb R)\}$, and on the diagonal they are the Betti numbers $\beta_q(K_{\mathbf a})$ (\cite{carlsson2009theory}).

\paragraph{The diagonal case}
For any parameter vector $\boldsymbol{a}$, setting
$\boldsymbol{b}=\boldsymbol{a}$ gives the diagonal case.
The restricted chain space then satisfies
$C_{q+1}^{\boldsymbol{a},\boldsymbol{a}}
=C_{q+1}(K_{\boldsymbol{a}};\mathbb{R})$,
so the restricted boundary map coincides with the ordinary
boundary map of $K_{\boldsymbol{a}}$. Consequently, the
persistent Laplacian reduces to the combinatorial Hodge Laplacian:
\begin{equation}
L_q^{\boldsymbol{a},\boldsymbol{a}}
=
L_q(K_{\boldsymbol{a}})
=
B_{q+1}^{\boldsymbol{a}}
(B_{q+1}^{\boldsymbol{a}})^{\mathsf T}
+
(B_q^{\boldsymbol{a}})^{\mathsf T}
B_q^{\boldsymbol{a}},
\label{eq:diagonal_grid_laplacian}
\end{equation}
where $B_q^{\boldsymbol{a}}$ denotes the $q$th boundary
matrix of $K_{\boldsymbol{a}}$ and its nullity equals $\beta_q(K_{\boldsymbol{a}})$. 
This identity holds at every parameter vector in the
bifiltration. Here, ``diagonal'' refers to equality of the
two parameter vectors indexing the operator, rather than
equality of the two filtration coordinates.


\subsection{Laplacian Feature Extraction}
\label{sec:laplacian_features}

We refer to the complete representation as \emph{Laplacian
features}, because both harmonic and non-harmonic channels
are determined by Laplacian spectra.
At grid point $(i,j)$, let
$L_q^{ij}=L_q(K_{ij})$ and let
$\Lambda_q^{ij}$ be its eigenvalue multiset.
In exact arithmetic, the harmonic channel is
\begin{equation}
b_q^{ij}
=
\dim\ker L_q^{ij}
=
\beta_q(K_{ij}).
\end{equation}
For numerical computation, zero eigenvalues are identified
using a tolerance $\varepsilon_{\mathrm{eig}}$.
The numerical zero count approximates the exact nullity;
it should not be identified with the exact Betti number
without adequate spectral separation.
Define the numerically positive eigenvalue multiset
\begin{equation}
\Lambda_q^{ij,+}
=
\{\lambda\in\Lambda_q^{ij}:
\lambda>\varepsilon_{\mathrm{eig}}\}.
\end{equation}
The non-harmonic summaries are
\begin{equation}
\mathbf{s}_q^{ij}
=
\left(
\min\Lambda_q^{ij,+},
\max\Lambda_q^{ij,+},
\frac{\sum_{\lambda\in\Lambda_q^{ij,+}}\lambda}
{|\Lambda_q^{ij,+}|}
\right).
\end{equation}
If this multiset is empty, all three summaries are set to
zero. Empty complexes contribute zero harmonic and
non-harmonic channels.

Let $\mathcal{Q}_{\mathrm{spec}}\subseteq\{0,1\}$ specify
the dimensions used for non-harmonic features.
The feature vector at one grid point is
\begin{equation}
\mathbf{c}_{ij}
=
\left(
b_0^{ij},b_1^{ij},
\{\mathbf{s}_q^{ij}\}_{q\in\mathcal{Q}_{\mathrm{spec}}}
\right)
\in\mathbb{R}^{C},
\qquad
C=2+3|\mathcal{Q}_{\mathrm{spec}}|.
\end{equation}
In particular, $C=8$ when both $L_0$ and $L_1$ are used,
and $C=5$ when the non-harmonic summaries use only $L_0$.
Arranging these values gives a tensor
$\mathcal{T}\in\mathbb{R}^{C\times m\times n}$ and the
fixed-length fingerprint
\begin{equation}
\Phi(G;f,g)=\operatorname{vec}(\mathcal{T})
\in\mathbb{R}^{Cmn}.
\end{equation}

If $K_{ij}$ has no $2$-simplices, then $L_1^{ij} = B_1^{\top}B_1$ and $L_0^{ij} = B_1B_1^{\top}$ have the same positive eigenvalues, so $\mathbf s_1^{ij} = \mathbf s_0^{ij}$.
A complete algorithm to extract  Multi-parameter Laplacian features is provided in~\Cref{alg:mptl_single_graph}.

\begin{algorithm}[!t]
\caption{MPTL Feature Extraction for a Single Molecular Graph}
\label{alg:mptl_single_graph}
\begin{algorithmic}[1]

\REQUIRE Molecular interaction graph $\G=(\V,\E)$;
node filtration $f:\V\rightarrow\mathbb{R}$;
edge filtration $g:\E\rightarrow\mathbb{R}$;
increasing thresholds $\{a_i\}_{i=1}^{R}$ and
$\{b_j\}_{j=1}^{S}$;
spectral dimensions $\mathcal{Q}$;
eigenvalue tolerance $\varepsilon>0$.

\ENSURE MPTL feature vector $\mathbf{z}$.

\STATE $C \gets 2+3|\mathcal{Q}|$
\STATE Initialize feature tensor
$\mathcal{F}\gets\mathbf{0}\in\mathbb{R}^{C\times R\times S}$

\FOR{$i=1,\ldots,R$}
    \STATE $\V_i\gets\{v\in \V:f(v)\leq a_i\}$

    \FOR{$j=1,\ldots,S$}
        \STATE $\E_{ij}\gets
        \{\{u,v\}\in \E:u,v\in \V_i,\;
        g(\{u,v\})\leq b_j\}$

        \STATE Construct the graph $\G_{ij}=(\V_i,\E_{ij})$

        \IF{$\V_i=\emptyset$}
            \STATE \textbf{continue}
            \COMMENT{All channels remain zero}
        \ENDIF

        \STATE $K_{ij}\gets
        \operatorname{Cl}_{\leq 2}(\G_{ij})$
        \COMMENT{Vertices, edges, and filled triangles}

        \STATE Orient simplices using a fixed vertex ordering
        \STATE Construct boundary matrices $B_1$ and $B_2$
        \STATE $n_0\gets |\V_i|$;\quad $n_1\gets |\E_{ij}|$

        \STATE $\beta_0\gets n_0-\operatorname{rank}(B_1)$
        \STATE $\beta_1\gets
        n_1-\operatorname{rank}(B_1)-\operatorname{rank}(B_2)$

        \STATE $\mathcal{F}_{1,i,j}\gets\beta_0$
        \STATE $\mathcal{F}_{2,i,j}\gets\beta_1$
        \STATE $c\gets 3$

        \FOR{$q\in\mathcal{Q}$ in increasing order}
            \STATE $L_q\gets
            B_{q+1}B_{q+1}^{\mathsf T}
            +B_q^{\mathsf T}B_q$
            \COMMENT{The lower term is zero for $q=0$}

            \STATE Compute eigenvalues of $L_q$
            \STATE $\Lambda_q^+\gets
            \{\lambda\in\operatorname{spec}(L_q):
            \lambda>\varepsilon\}$
            \COMMENT{Retain multiplicities}

            \IF{$\Lambda_q^+\neq\emptyset$}
                \STATE $\mathcal{F}_{c,i,j}\gets
                \min\Lambda_q^+$
                \STATE $\mathcal{F}_{c+1,i,j}\gets
                \max\Lambda_q^+$
                \STATE $\mathcal{F}_{c+2,i,j}\gets
                \dfrac{1}{|\Lambda_q^+|}
                \sum_{\lambda\in\Lambda_q^+}\lambda$
            \ENDIF

            \STATE $c\gets c+3$
        \ENDFOR
    \ENDFOR
\ENDFOR

\STATE $\mathbf{z}\gets\operatorname{vec}(\mathcal{F})$
\COMMENT{Fixed channel--node--edge ordering}
\RETURN $\mathbf{z}$

\end{algorithmic}
\end{algorithm}

\subsection{Stability of the Sampled Laplacian Features}
\label{sec:mptl_stability}

Our representation combines harmonic and non-harmonic
information from Laplacians evaluated on a fixed
bifiltration grid. We therefore examine when perturbations
of the node and edge filtration values preserve these
operators and their extracted features.

\begin{proposition}[Local invariance of sampled Laplacians]
Fix the graph $\G$, the parameter grid, and the
feature-extraction rule. Use unweighted combinatorial Laplacians
with consistent simplex orderings and orientations.
Assume that every node filtration value is at least
$\gamma>0$ away from every node threshold, and every
edge filtration value is at least $\gamma$ away from
every edge threshold.

If the perturbed functions satisfy
\begin{equation}
\|f-\widetilde f\|_\infty<\gamma,
\qquad
\|g-\widetilde g\|_\infty<\gamma,
\end{equation}
then, at every grid cell $(i,j)$,
\begin{equation}
L_q\!\left(K^{f,g}_{ij}\right)
=
L_q\!\left(K^{\widetilde f,\widetilde g}_{ij}\right),
\qquad q\in\{0,1\}.
\end{equation}
Consequently, both the harmonic and non-harmonic
Laplacian features remain unchanged:
\begin{equation}
\Phi(\G;f,g)
=
\Phi(\G;\widetilde f,\widetilde g).
\end{equation}
\end{proposition}

\begin{proof}
The perturbations are too small to move any node or
edge filtration value across a sampled threshold.
Therefore, every grid cell contains exactly the same
vertices, edges, and triangles before and after
perturbation. The corresponding boundary matrices
and unweighted Hodge Laplacians are identical.
Their zero-eigenvalue multiplicities and positive
eigenvalue summaries are consequently unchanged.
\end{proof}
The proposition establishes local robustness to attribute perturbations that preserve grid-cell
memberships.
The bifiltration and its sampled Laplacian features require
different stability statements. Let $(f,g)$ and
$(\widetilde f,\widetilde g)$ be functions on the same fixed
base graph, and assume
\begin{equation}
\|f-\widetilde f\|_\infty\leq\delta,
\qquad
\|g-\widetilde g\|_\infty\leq\delta.
\label{eq:attribute_perturbation}
\end{equation}
The two coordinates are understood to have fixed scales
when a common bound $\delta$ is used.

\begin{theorem}[Stability under parameter shifts]
\label{thm:bifiltration_shift}
For every $(s,t)\in\mathbb{R}^2$,
\begin{equation}
K^{f,g}_{s,t}
\subseteq
K^{\widetilde f,\widetilde g}_{s+\delta,t+\delta},
\qquad
K^{\widetilde f,\widetilde g}_{s,t}
\subseteq
K^{f,g}_{s+\delta,t+\delta}.
\end{equation}
These inclusions induce a $\delta$-interleaving of the
corresponding homology persistence modules under diagonal
parameter translation.
\end{theorem}

\begin{proof}
Let $\sigma\in K^{f,g}_{s,t}$. Every vertex
$v\in\sigma$ satisfies $f(v)\leq s$. By the
perturbation bound,
\[
\widetilde f(v)\leq f(v)+\delta\leq s+\delta.
\]
Similarly, every edge $e\subseteq\sigma$ satisfies
$g(e)\leq t$, and therefore
\[
\widetilde g(e)\leq g(e)+\delta\leq t+\delta.
\]
Thus, all vertices and edges of $\sigma$ satisfy
the perturbed thresholds $(s+\delta,t+\delta)$,
so $\sigma\in
K^{\widetilde f,\widetilde g}_{s+\delta,t+\delta}$.
This proves the first inclusion. Exchanging the
original and perturbed functions proves the second.
Composing these inclusions gives
\[
K^{f,g}_{s,t}
\hookrightarrow
K^{\widetilde f,\widetilde g}_{s+\delta,t+\delta}
\hookrightarrow
K^{f,g}_{s+2\delta,t+2\delta},
\]
which is the canonical inclusion within the original
bifiltration. The analogous composition holds for
the perturbed bifiltration. All these maps commute
with the filtration inclusions because they are
inclusions within the same ambient simplicial
complex. Applying homology therefore gives the
claimed $\delta$-interleaving.
\end{proof}

\subsection{Prediction Model and Training}
\label{sec:prediction_training}

The extracted Laplacian features provide a fixed-length
representation $\mathbf z_i=\Phi(X_i)$ for each input.
We use gradient boosting (GB) for regression and a
multilayer perceptron (MLP) for classification.
These conventional predictors allow us to evaluate
the usefulness of the representation without introducing
a task-specific prediction architecture.

For regression, GB constructs an additive ensemble
of regression trees:
\begin{equation}
\widehat y_i
=
b+\eta\sum_{m=1}^{M}T_m(\mathbf z_i),
\end{equation}
where $b$ is the initial constant prediction,
$T_m$ is the $m$th regression tree, $\eta$ is the
learning rate, and $M$ is the number of trees.
The trees are fitted sequentially to reduce the
squared prediction error. For the training index
set $\mathcal I_{\mathrm{tr}}$, the objective is
\begin{equation}
\mathcal L_{\mathrm{reg}}
=
\frac{1}{|\mathcal I_{\mathrm{tr}}|}
\sum_{i\in\mathcal I_{\mathrm{tr}}}
(\widehat y_i-y_i)^2.
\end{equation}

\begin{figure}[t]
    \centering
    \includegraphics[width=\textwidth]{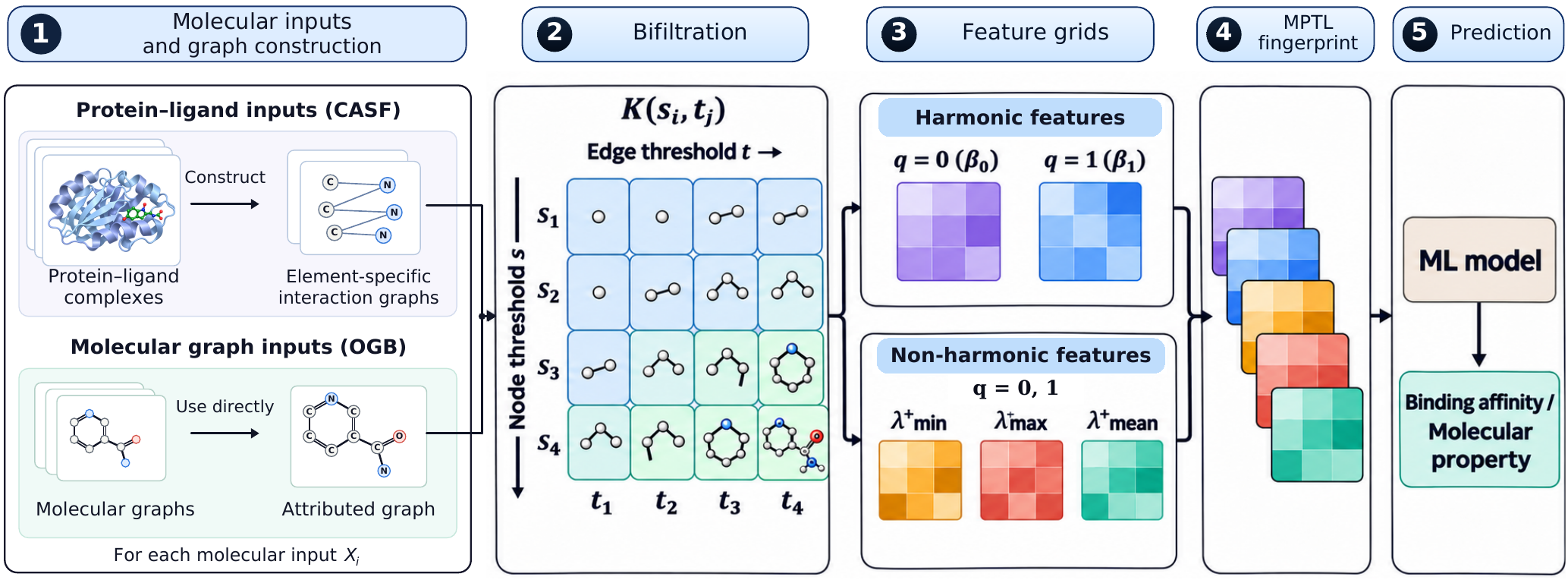}
\caption{Overview of the multiparameter persistent topological
Laplacian (MPTL) framework for drug discovery.
CASF protein--ligand complexes are converted into element-specific
interaction graphs, while OGB provides attributed molecular graphs
directly. For each molecular input, node and edge filtration
functions define a bifiltration. At each parameter-grid point,
the combinatorial Laplacians $L_0$ and $L_1$ yield harmonic
features, given by the zero-eigenvalue multiplicities
$\beta_0$ and $\beta_1$, and non-harmonic features, given by
the minimum, maximum, and mean of their strictly positive
eigenvalues. The resulting feature grids are stacked and
flattened into a fixed-length fingerprint, which is supplied
to a machine learning model for protein--ligand binding-affinity
or molecular property prediction.}
    \label{fig:mptl_pipeline}
\end{figure}

For classification, the MLP transforms the fingerprint
through fully connected layers with nonlinear
activations and produces one output logit per binary
prediction task. The predicted probability for
input $i$ and task $k$ is
\begin{equation}
p_{ik}
=
\operatorname{sigmoid}
\left([h_\theta(\mathbf z_i)]_k\right),
\end{equation}
where $\theta$ denotes the trainable model parameters.
To accommodate both single-task and multitask
classification with missing labels, we minimize
the masked binary cross-entropy:
\begin{equation}
\mathcal L_{\mathrm{cls}}
=
-\frac{1}{|\mathcal O_{\mathrm{tr}}|}
\sum_{(i,k)\in\mathcal O_{\mathrm{tr}}}
\left[
y_{ik}\log p_{ik}
+
(1-y_{ik})\log(1-p_{ik})
\right],
\end{equation}
where $\mathcal O_{\mathrm{tr}}$ contains the observed
training input--task label pairs. Missing labels
do not contribute to the loss.
The model configurations, optimization procedures,
and model-selection protocols are described in~\Cref{subsec:baselines_implementation} and the pipeline of our model is provided in~\Cref{fig:mptl_pipeline}.

\section{Experiments and Results}\label{sec:experiments}
Our experiments investigate whether combining multi-parameter filtration with Laplacian spectral information improves molecular
representation. We organize the evaluation around three
research questions, \textbf{RQ1}: \textit{How do multiparameter filtrations affect
    predictive performance?}, \textbf{RQ2}: \textit{Does Laplacian spectral information complement
    homological representations?}, \textbf{RQ3}: \textit{How competitive is MPTL with existing
    molecular prediction methods?} We conduct the following experiments to address these questions.

\subsection{Datasets and Evaluation Protocol}
\label{subsec:datasets_evaluation}

We evaluate our framework on molecular graph classification
and protein--ligand binding-affinity prediction task.
Table~\ref{tab:dataset_statistics} summarizes the datasets,
prediction targets, and evaluation metrics.

\paragraph{Molecular graph classification.}
We use six molecular datasets distributed through the
Open Graph Benchmark (OGB): SIDER, ClinTox, BACE, BBBP,
ToxCast, and Tox21~\citep{wu2018moleculenet,hu2020open}.
We directly use the molecular graphs, atom and bond attributes,
and labels supplied by OGB without additional structural
preprocessing. All experiments follow the official OGB
training, validation, and test partitions.

\paragraph{Protein--ligand binding-affinity prediction.}
We evaluate on CASF-2007, CASF-2013, and CASF-2016 for protein-ligand binding-affinity prediction 
~\citep{cheng2009comparative,li2014comparative,su2019comparative}.
For each benchmark, the core set serves as the test set,
and the corresponding refined set, excluding all core-set
complexes, serves as the training set. 
Structural preprocessing
retains heavy atoms at their supplied coordinates and
extracts local protein--ligand interaction neighborhoods.
The detailed structure-reading and atom-selection procedures
are provided in~\cref{app:dataset_details}.


\begin{table}[t]
\centering
\caption{Summary of the datasets used in our experiments.
For OGB molecular datasets, the sample count denotes the total
number of molecular graphs, and the task count denotes the
number of binary prediction targets.
For CASF benchmarks, the sample count denotes the number of
protein--ligand complexes}
\label{tab:dataset_statistics}

\small
\renewcommand{\arraystretch}{1.15}
\resizebox{\linewidth}{!}{%
\begin{tabular}{llccl}
\toprule
Dataset & Prediction type & \# Samples (train/test) & \# Tasks
& Evaluation metrics \\
\midrule
\multicolumn{5}{l}{\textit{Molecular graph classification}} \\
\midrule
SIDER   & Classification & 1,427  & 27  & ROC-AUC (\%) \\
ClinTox & Classification & 1,477  & 2   & ROC-AUC (\%) \\
BACE    & Classification & 1,513  & 1   & ROC-AUC (\%) \\
BBBP    & Classification & 2,039  & 1   & ROC-AUC (\%) \\
ToxCast & Classification & 8,576  & 617 & ROC-AUC (\%) \\
Tox21   & Classification & 7,831  & 12  & ROC-AUC (\%) \\
\midrule
\multicolumn{5}{l}{\textit{Protein--ligand binding-affinity prediction}} \\
\midrule
CASF-2007 & Regression & 1,300 (1,105/195) & 1
& Pearson $r$, Spearman $\rho$, RMSE, MAE \\
CASF-2013 & Regression & 2,958 (2,763/195) & 1
& Pearson $r$, Spearman $\rho$, RMSE, MAE \\
CASF-2016 & Regression & 4,057 (3,772/285) & 1
& Pearson $r$, Spearman $\rho$, RMSE, MAE \\
\bottomrule
\end{tabular}%
}
\end{table}

\subsection{Baselines and Implementation Details}
\label{subsec:baselines_implementation}

\paragraph{Topological baselines}
We compare four representation variants persistent homology (PH), persistent topological Laplacian (PTL), multiparameter
persistent homology (MPH), and multiparameter persistent
topological Laplacian (MPTL).
PH and MPH provide homological representations under
single-parameter and multiparameter filtrations, respectively.
PTL and MPTL augment the corresponding representations
with Laplacian spectral descriptors.
These comparisons examine the contributions of filtration
dimensionality and spectral information within each
prediction setting.

\paragraph{External baselines}
For molecular graph classification, we compare against
message-passing networks (GCN, GIN, GraphSAGE, and GAT),
graph transformers (GPS and SGFormer), the graph-image
representation method G2Image~\citep{uddin2026nodes}, and
other recent graph learning approaches, including
DropConn with GIN~\citep{zhang2023dropconn},
CAT with GCN~\citep{bause2025maximally}, and
GraphTCL~\citep{korkmaz2026graphtcl}.

For protein--ligand binding-affinity prediction, we compare
against the standard scoring functions and learning-based
methods listed in Table~\ref{tab:casf_all_pearson}, including recent baselines such as
Pafnucy~\citep{stepniewska2018development}, EIGN~\citep{yang2025edge}, and PLEC~\citep{wojcikowski2019development}. External baseline results are
reported from the corresponding references cited in the
tables, whereas PH, PTL, MPH, and MPTL are evaluated under
a common experimental protocol using our implementation.
\paragraph{Implementation Details --- CASF Experiments}
\label{sec:impl_casf_main}

We evaluate on the CASF-2007, CASF-2013, and CASF-2016 benchmarks using
the standard refined-set/core-set splits (1{,}105 training and 195 test
complexes for CASF-2007).
For each protein--ligand complex we construct 36 element-specific
interaction graphs following~\citep{cang2018integration}, one for each pair
$(a,b)\in\{\mathrm{C,N,O,S}\}\times\{\mathrm{C,N,O,S,P,F,Cl,Br,I}\}$.
Each graph is bipartite: the protein-side vertices are atoms of element $a$
within 12~\AA{} of any ligand atom of element $b$, and the ligand-side
vertices are all atoms of element $b$.
Cross-molecule edges are weighted by the Lorentz kernel
\begin{equation}
  w_{uv}
  = 1 - \frac{1}{\displaystyle 1+\!\left(\frac{d_{uv}}{\tau(R_a+R_b)}\right)^{\!\nu}},
  \quad \tau=1,\;\nu=3,
  \label{eq:lorentz}
\end{equation}
where $d_{uv}$ is the interatomic Euclidean distance and $R_a$, $R_b$ are
van der Waals radii.
The weighted node degree $q(v)=\sum_{u}w_{uv}$, summed over
opposite-molecule neighbours, is computed once and fixed as the second
filtration parameter. The bifiltration uses 12 evenly spaced distance thresholds
on $[0,12]$~\AA. The 12 weighted-degree thresholds are fitted
separately for each element pair using quantiles of
training-set vertex strengths, with the final threshold fixed
at zero to include all vertices.

For each cell of the resulting $12\times12$ grid, we extract
harmonic features (the zero-eigenvalue multiplicities
$\beta_0$ and $\beta_1$) and non-harmonic spectral features
(the minimum, maximum, and mean of the strictly positive
eigenvalues of each Laplacian). These features are
concatenated into a fixed-length vector and used to train
a gradient-boosted regression tree model. The model uses 20{,}000 estimators, a learning rate of 0.001,
a maximum tree depth of 8, and a subsampling fraction of 0.7.
Results are reported as mean $\pm$ standard deviation
over 10 runs with different random seeds. 

\paragraph{Implementation Details --- OGB Experiments}
\label{sec:impl_ogb_main}

We also evaluate our model on six OGB molecular graph
classification benchmarks using the standard OGB scaffold-based
splits, with ROC-AUC as the evaluation metric~\citep{hu2020open}.

We construct the bifiltration using a node filtration and
an edge filtration. For BBBP, ClinTox,
Tox21, and ToxCast, the node
filtration uses the sum of each node's input features,
providing an attribute-based ordering of vertices.
For BACE and SIDER, we use the heat kernel
signature (HKS, Equation~\ref{eq:hks}) to obtain a
diffusion-based ordering that captures information about
the structural neighborhoods of vertices.
For all datasets, the edge filtration uses the absolute
Pauling electronegativity difference $|\chi_u-\chi_v|$
between bonded atom pairs. Ten node thresholds and ten edge
thresholds are determined using quantiles of the respective
filtration values in the training set.
For each cell of the resulting $10\times10$ bifiltration
grid, we construct the simplicial complex by filling
triangles identified through clique detection and compute
the Laplacians $L_0$ and $L_1$. We extract harmonic features
(the zero-eigenvalue multiplicities $\beta_0$ and $\beta_1$)
and non-harmonic spectral features (the minimum, maximum,
and mean of the strictly positive eigenvalues of each
Laplacian).

The resulting Laplacian features are used to train an Multi-Layer Perceptron (MLP)
with three hidden layers, each of dimension 256.
The model is trained for 500~epochs using the Adam optimizer
with a learning rate of $10^{-4}$ and a dropout rate of 0.5.
We select the checkpoint with the highest validation ROC-AUC
after a dataset-specific warmup period. Results are reported
as mean $\pm$ standard deviation over five runs with different
random seeds. Additional implementation details are provided in~\cref{app:impl_casf} and~\cref{app:impl_ogb}.

\begin{table}[t]
\centering
\caption{ROC-AUC (\%) comparison on six OGB molecular graph
classification datasets. Results are reported as mean $\pm$
standard deviation. The best, second-best, and third-best
results in each column are highlighted in
\textcolor{blue}{blue}, \textcolor{purple}{purple}, and
\textcolor{teal}{teal}, respectively.
\emph{Avg.\ Dev.} denotes the average gap, in percentage
points, from the highest mean ROC-AUC on each dataset.
\emph{Avg.\ Rank} denotes the average rank across datasets,
with rank 1 indicating the best performance.
Both averages exclude missing entries.}
\label{tab:ogbg_mptl_baselines}
\renewcommand{\arraystretch}{1.1}
\resizebox{\linewidth}{!}{%
\begin{tabular}{lcccccc|cc}
\toprule
Method
  & SIDER & ClinTox & BACE & BBBP & ToxCast & Tox21
  & Avg.\ Dev.\ $\downarrow$
  & Avg.\ Rank $\downarrow$ \\
\midrule

GCN
& \meanstd{58.20}{2.59}
& \meanstd{75.56}{3.12}
& \meanstd{71.90}{4.04}
& \meanstd{65.60}{1.43}
& \meanstd{56.78}{3.04}
& \meanstd{74.68}{1.09}
& 7.97 & 8.83 \\

GIN
& \meanstd{57.73}{3.46}
& \meanstd{76.10}{3.00}
& \meanstd{72.43}{4.36}
& \meanstd{65.76}{1.91}
& \meanstd{60.33}{2.00}
& \meanstd{75.63}{1.94}
& 7.09 & 7.67 \\

GSAGE
& \meanstd{58.95}{1.97}
& \meanstd{81.90}{5.47}
& \meanstd{72.21}{4.04}
& \meanstd{64.00}{2.16}
& \meanstd{\second{66.64}}{1.92}
& \meanstd{75.17}{1.94}
& 5.28 & 6.17 \\

GAT
& \meanstd{59.67}{2.34}
& \meanstd{84.07}{4.52}
& \meanstd{72.89}{4.00}
& \meanstd{66.29}{3.06}
& \meanstd{64.71}{1.49}
& \meanstd{\third{76.03}}{1.72}
& 4.48 & \third{4.33} \\

GPS
& \meanstd{59.55}{1.53}
& \meanstd{76.14}{4.68}
& \meanstd{67.47}{3.86}
& \meanstd{65.06}{1.52}
& \meanstd{58.66}{0.69}
& \meanstd{70.97}{0.43}
& 8.78 & 9.00 \\

SGFormer
& \meanstd{58.32}{0.80}
& \meanstd{78.07}{1.26}
& \meanstd{66.24}{4.78}
& \meanstd{66.08}{1.31}
& \meanstd{63.13}{0.23}
& \meanstd{72.97}{0.45}
& 7.62 & 8.00 \\

G2Image$^{*}$
& \meanstd{\third{60.13}}{1.85}
& \meanstd{81.72}{1.02}
& \meanstd{76.85}{1.22}
& \meanstd{65.34}{1.72}
& \meanstd{\best{69.13}}{1.03}
& \meanstd{\best{77.32}}{1.60}
& \third{3.34} & \second{4.17} \\

DropConn + GIN
& \meanstd{54.80}{0.26}
& \meanstd{\best{85.17}}{3.00}
& \meanstd{\third{81.41}}{0.78}
& \meanstd{\second{69.26}}{1.71}
& \meanstd{63.25}{0.40}
& \meanstd{74.08}{0.67}
& 3.76 & 5.33 \\

CAT + GCN
& \meanstd{57.90}{1.80}
& ---
& \meanstd{79.20}{1.50}
& \meanstd{\third{68.31}}{1.70}
& \meanstd{\third{66.20}}{0.80}
& \meanstd{74.90}{0.80}
& 3.77 & 5.00 \\

GraphTCL
& \meanstd{\second{60.58}}{1.30}
& \meanstd{\third{84.17}}{1.13}
& \meanstd{\second{82.76}}{1.81}
& \meanstd{66.86}{2.78}
& \meanstd{63.47}{0.29}
& \meanstd{72.73}{1.06}
& \second{3.33} & 4.50 \\

\midrule
MPTL
& \meanstd{\best{63.61}}{0.91}
& \meanstd{\second{85.08}}{1.27}
& \meanstd{\best{83.98}}{0.79}
& \meanstd{\best{71.33}}{0.61}
& \meanstd{64.20}{0.50}
& \meanstd{\second{76.06}}{0.42}
& \best{1.05} & \best{2.00} \\

\bottomrule
\end{tabular}%
}
\end{table}

\subsection{Main Results}
\label{subsec:main_results}

\paragraph{Molecular property prediction}
Table~\ref{tab:ogbg_mptl_baselines} compares MPTL with
the selected baselines on six molecular classification
datasets. MPTL achieves the highest mean ROC-AUC on
three datasets: SIDER, BACE, and BBBP.
On SIDER, BACE, and BBBP, it improves over the strongest
listed baseline by 3.03, 1.22, and 2.07 percentage points,
respectively. It also achieves the second-highest mean
on ClinTox and Tox21, reaching 85.08\% and 76.06\%,
respectively, and therefore ranks among the top two methods
of the six datasets.
This performance is reflected in the aggregate measures:
MPTL achieves the lowest average rank of 2.0, compared
with 4.17 for the next-best method, G2Image.
It also achieves the lowest average deviation from the
dataset-wise best scores, at 1.05 percentage points,
compared with 3.34 for G2Image and 3.33 for GraphTCL.
Together, these measures indicate that MPTL combines
strong relative rankings with small average gaps from
the best reported results.
Although MPTL achieves competitive performance on ToxCast,
its ROC-AUC is 4.93 percentage points below that of the
best-performing model. ToxCast contains 617 prediction
tasks~\citep{hu2020open}, requiring a shared molecular
representation to support a broad range of prediction
endpoints. One possible explanation is that leading
methods, such as G2Image and GraphSAGE, combine chemical
node attributes with deep neural architectures,
while our approach compresses attribute information
through filtration functions. This compression may discard chemical
information relevant to individual endpoints.
Overall, the results support the effectiveness of MPTL
Laplacian features with a relatively simple MLP predictor,
while identifying ToxCast as an important setting for
further improvement.

\begin{table}[!t]
\centering
\small
\caption{Comparison of reported Pearson correlation coefficients
($r$, higher is better) on CASF-2007, CASF-2013, and CASF-2016.
Baseline results are reported from the benchmark studies
\citep{cheng2009comparative,li2014comparative,
su2019comparative,wang2017improving}
and the additional studies cited below.
Methods are ordered by ascending CASF-2016 correlation.
The best, second-best, and third-best values among the listed
methods in each column are highlighted in \best{blue}, \second{purple},
and \third{teal}, respectively.
A dash indicates an unreported result in the selected sources.}

\label{tab:casf_all_pearson}
\renewcommand{\arraystretch}{1.05}
\begin{tabular}{lccc}
\toprule
Method & CASF-2007 & CASF-2013 & CASF-2016 \\
\midrule
PMF@SYBYL
& $0.268$ & $0.221$ & $0.262$ \\

London-dG@MOE
& -- & 0.242 & 0.405 \\

GoldScore@GOLD
& $0.295$ & $0.483$ & $0.416$ \\

PMF@DS
& $0.445$ & $0.364$ & $0.422$ \\

Jain@DS
& $0.316$ & $0.408$ & $0.457$ \\

GlideScore-XP
& $0.457$ & $0.277$ & $0.467$ \\

LUDI3@DS
& 0.487 & 0.487 & 0.502 \\

GlideScore-SP
& -- & $0.452$ & $0.513$ \\

D-Score@SYBYL
& 0.392 & 0.526 & $0.531$ \\

LigScore2@DS
& $0.464$ & $0.456$ & 0.540 \\

Affinity-dG@MOE
& -- & 0.482 & 0.552 \\

Alpha-HB@MOE
& -- & 0.511 & 0.569 \\

G-Score@SYBYL
& 0.492 & 0.558 & $0.572$ \\

ChemScore@GOLD
& $0.441$ & $0.536$ & $0.574$ \\

PLP1@DS
& 0.545 & 0.568 & 0.581 \\

ChemScore@SYBYL
& 0.555 & 0.592 & 0.590 \\

ASE@MOE
& -- & 0.544 & 0.591 \\

DrugScore$^{\mathrm{CSD}}$
& 0.569 & -- & 0.596 \\

AutoDock Vina
& 0.566 & 0.557 & 0.604 \\

X-Score$^{\mathrm{HM}}$
& \third{0.644} & 0.614 & 0.609 \\

ChemPLP@GOLD
& -- & 0.579 & $0.614$ \\

ASP@GOLD
& $0.534$ & 0.556 & $0.617$ \\

$\Delta\mathrm{SAS}$
& -- & 0.606 & 0.625 \\

Pafnucy~\citep{stepniewska2018development}
& -- & 0.700 & 0.780 \\

EIGN~\citep{yang2025edge}
& -- & \second{0.758} & 0.815 \\

$\Delta_{\mathrm{Vina}}\mathrm{RF}_{20}$
& \second{0.732} & 0.686 & \third{0.816} \\

PLEC~\citep{wojcikowski2019development}
& -- & \third{0.757} & \second{0.817} \\

\midrule
MPTL (ours)
& \best{0.826}
& \best{0.788}
& \best{0.834} \\
\bottomrule
\end{tabular}
\end{table}

\begin{figure*}[t]
    \centering
    \begin{subfigure}[t]{0.32\textwidth}
        \centering
        \includegraphics[width=\linewidth]
        {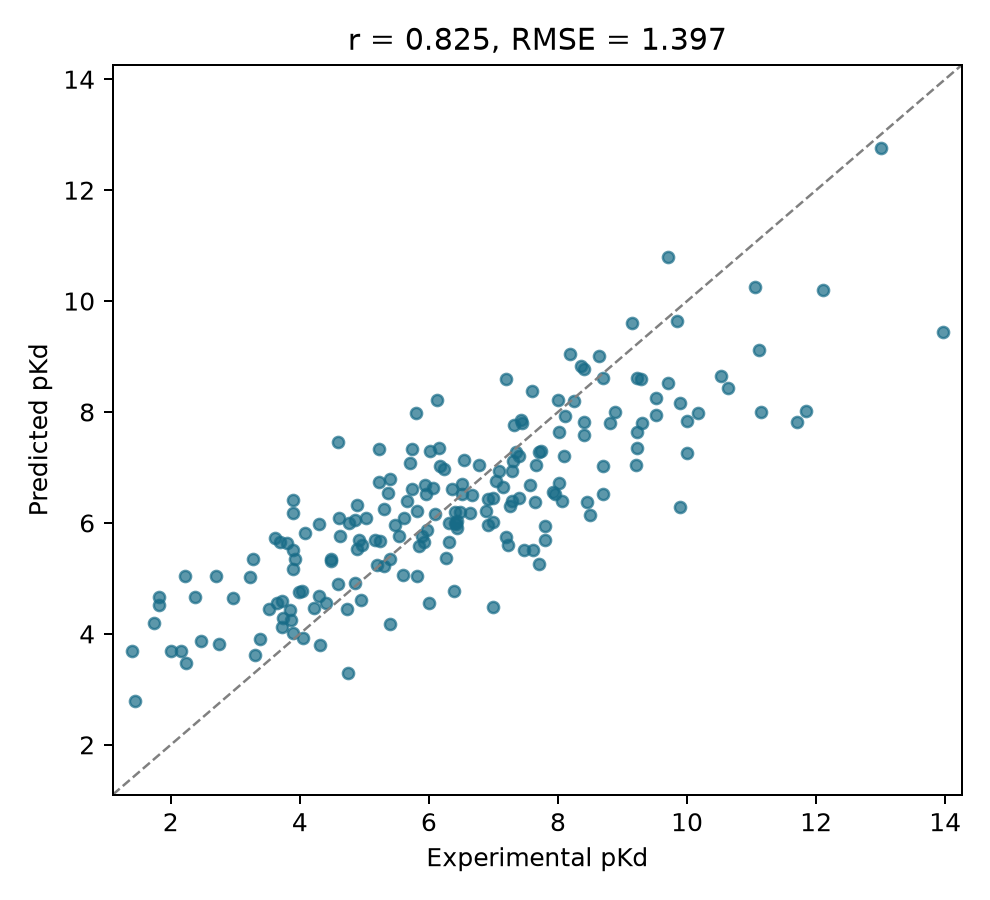}
        \caption{CASF-2007}
    \end{subfigure}
    \hfill
    \begin{subfigure}[t]{0.32\textwidth}
        \centering
        \includegraphics[width=\linewidth]
        {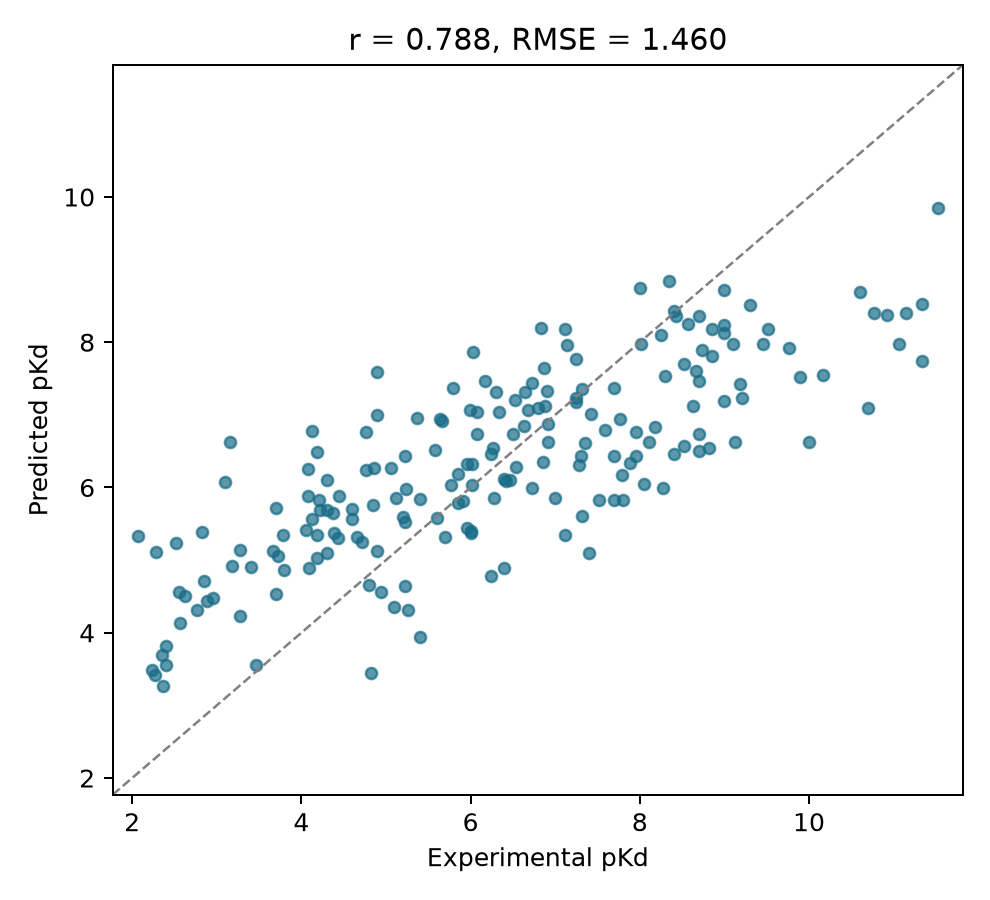}
        \caption{CASF-2013}
    \end{subfigure}
    \hfill
    \begin{subfigure}[t]{0.32\textwidth}
        \centering
        \includegraphics[width=\linewidth]
        {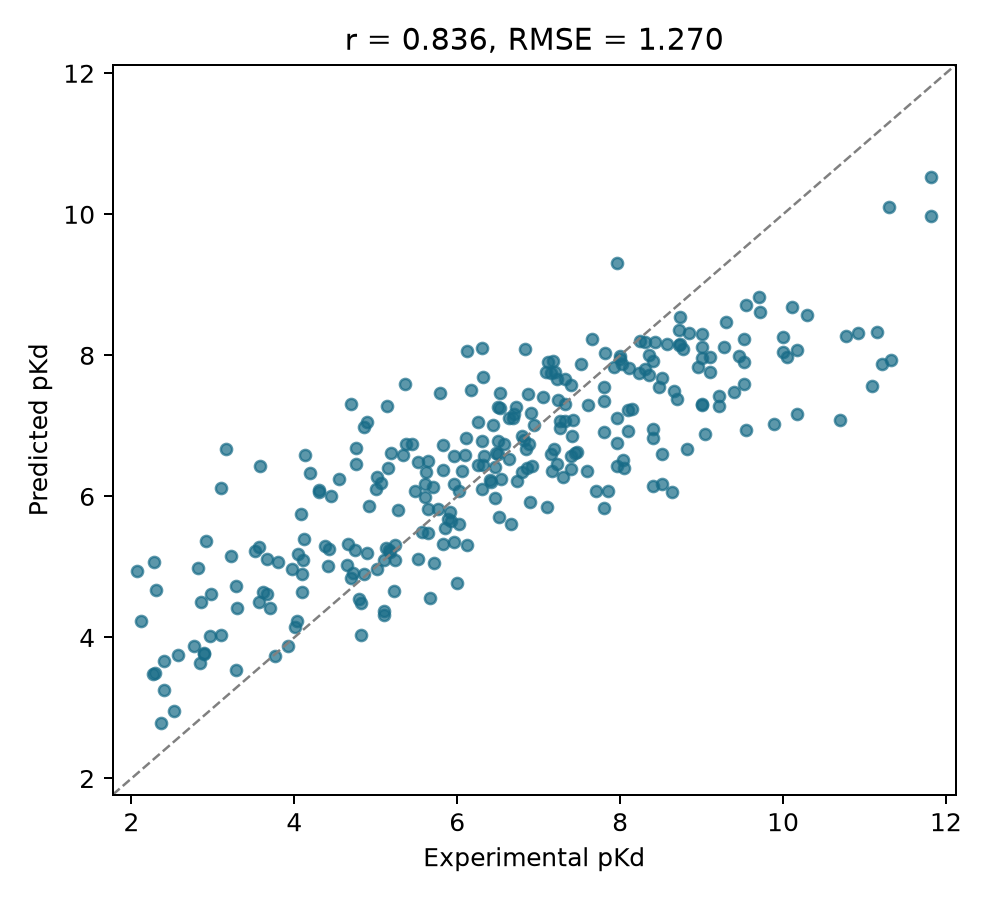}
        \caption{CASF-2016}
    \end{subfigure}

    \caption{
    Experimental versus predicted protein--ligand binding
    affinities using MPTL features on the CASF-2007,
    CASF-2013, and CASF-2016 test sets.
    Each point represents one protein--ligand complex,
    and the dashed line indicates perfect agreement
    ($y=x$). Affinities are expressed on the logarithmic
    $\mathrm{p}K$ scale. All panels use random seed~0;
    the displayed Pearson correlation coefficients and
    RMSE values correspond to that run.
    }
    \label{fig:casf_affinity_predictions}
\end{figure*}

\paragraph{Protein--ligand binding-affinity prediction}
Table~\ref{tab:casf_all_pearson} reports Pearson correlation
coefficients on CASF-2007, CASF-2013, and CASF-2016.
MPTL achieves the highest reported correlation among
the listed methods on all three benchmarks, with
$r=0.826$, $0.788$, and $0.834$, respectively.
On CASF-2007, MPTL exceeds
$\Delta_{\mathrm{Vina}}\mathrm{RF}_{20}$ by 0.094.
On CASF-2013, it improves over EIGN and PLEC by
0.030 and 0.031, respectively. On CASF-2016, MPTL
surpasses PLEC, the strongest listed baseline,
by 0.017, and
$\Delta_{\mathrm{Vina}}\mathrm{RF}_{20}$ by 0.018.
Figure~\ref{fig:casf_affinity_predictions} visualizes the experimental
and predicted binding affinities on the three CASF test sets.
Predictions follow the overall experimental trends,
although lower affinities tend to be slightly overestimated
and higher affinities underestimated.
The displayed results correspond to single random seed,
while the tables summarize performance across ten runs.

These results indicate that the MPTL representation
provides useful information for binding-affinity
prediction, even when paired with a simple downstream
predictor. Together with the OGB results, these findings
support the applicability of MPTL to molecular
representation learning.

\subsection{Ablation Study}
\label{sec:ablation}

We compare PH, PTL, MPH, and MPTL to examine the contributions
of multiparameter filtrations and non-harmonic Laplacian
features. PH and MPH use homological descriptors, corresponding
to harmonic Laplacian information, whereas PTL and MPTL
add non-harmonic spectral summaries. Comparing PH with MPH
and PTL with MPTL evaluates the contribution of the additional
filtration parameter, while comparing PH with PTL and MPH
with MPTL examines the contribution of non-harmonic features.

\begin{table}[h]
\centering
\caption{Performance comparison on six molecular datasets.
Results are reported as mean $\pm$ standard deviation.
Bold values indicate the highest mean for each dataset.}
\label{tab:molecular_results}
\renewcommand{\arraystretch}{1.2}
\setlength{\tabcolsep}{7pt}
\resizebox{\textwidth}{!}{%
\begin{tabular}{lcccccc}
\toprule
Method & SIDER & ClinTox & BACE & BBBP & ToxCast & Tox21\\
\midrule
PH
& \meanstd{59.74}{0.29}
& \meanstd{69.30}{1.86}
& \meanstd{79.64}{0.63}
& \meanstd{68.14}{0.60}
& \meanstd{61.65}{0.16}
& \meanstd{70.48}{0.86}\\

PTL
& \meanstd{61.31}{0.73}
& \meanstd{75.69}{1.14}
& \meanstd{82.02}{0.94}
& \meanstd{69.53}{0.83}
& \meanstd{61.43}{0.87}
& \meanstd{71.93}{0.49}\\

MPH
& \meanstd{62.58}{0.54}
& \meanstd{76.11}{1.95}
& \meanstd{81.62}{0.95}
& \meanstd{\bf{73.10}}{0.59}
& \meanstd{63.58}{0.39}
& \meanstd{73.84}{0.62}\\

MPTL
& \meanstd{\bf{63.61}}{0.91}
& \meanstd{\bf{85.08}}{1.27}
& \meanstd{\bf{83.98}}{0.79}
& \meanstd{71.33}{0.61}
& \meanstd{\bf{64.20}}{0.50}
& \meanstd{\bf{76.06}}{0.42}\\
\bottomrule
\end{tabular}%
}
\end{table}

\paragraph{Effect of multiparameter filtrations (RQ1)}
Tables~\ref{tab:casf_gbm_comparison}
and~\ref{tab:molecular_results} assess the contribution
of multiparameter filtrations by comparing PH with MPH
and PTL with MPTL.
Both comparisons show improvements on all six OGB
datasets and across all reported metrics on the three
CASF benchmarks.
For CASF-2007, CASF-2013, and CASF-2016, extending PH
to MPH increases Pearson correlation by 0.0188, 0.0143,
and 0.0247, respectively.
On OGB, MPH improves over PH by 1.93--6.81 percentage
points in ROC-AUC, while MPTL improves over PTL by
0.44--9.39 percentage points.
These consistent improvements support the effectiveness
of jointly varying complementary filtration parameters
for the molecular prediction tasks considered here.

\paragraph{Contribution of non-harmonic features (RQ2)}
We also examine the contribution of non-harmonic Laplacian
features by comparing PH with PTL and MPH with MPTL.
PTL improves over PH on all three CASF benchmarks and
six of the six OGB datasets, while achieving similar
performance on ToxCast.
Within the multiparameter setting, MPTL improves over
MPH on CASF-2013 and CASF-2016 and on five OGB datasets.
For example, on CASF-2013, adding non-harmonic features
increases Pearson correlation from 0.7796 to 0.7877
and reduces RMSE from 1.4781 to 1.4612.
On OGB, the largest improvement occurs on ClinTox,
where ROC-AUC increases by 8.97 percentage points,
followed by gains of 2.36 and 2.22 percentage points
on BACE and Tox21, respectively.
However, MPH performs better than MPTL on CASF-2007
and BBBP. On CASF-2007, adding non-harmonic features
slightly decreases Pearson correlation from 0.8290
to 0.8262 and increases RMSE from 1.3895 to 1.3915.
On BBBP, ROC-AUC decreases by 1.77 percentage points,
from 73.10\% to 71.33\%.

These exceptions may reflect the difficulty of learning
a higher-dimensional representation from limited training
data, particularly on CASF-2007, or the limited additional
predictive value of positive-spectrum summaries when
harmonic features already capture much of the information
relevant to the target.

\begin{table}[!t]
\centering
\caption{Comparison of persistent homology (PH), persistent topological
Laplacian (PTL), multiparameter persistent homology (MPH), and
multiparameter persistent topological Laplacian (MPTL) across 10 runs
on the CASF datasets. Bold values indicate the best mean performance
among the four methods within each dataset.
Arrows indicate whether higher or lower values are preferred.}
\label{tab:casf_gbm_comparison}

\small
\renewcommand{\arraystretch}{1.2}
\resizebox{\linewidth}{!}{%
\begin{tabular}{llccccc}
\toprule
Dataset & Method
& \shortstack{Pearson\\$r \uparrow$}
& \shortstack{Spearman\\$\rho \uparrow$}
& \shortstack{RMSE\\(pKd) $\downarrow$}
& \shortstack{MAE\\(pKd) $\downarrow$}
& \shortstack{RMSE (kcal/mol)\\at 298 K $\downarrow$} \\
\midrule

CASF-2007 & PH
& \meanstd{0.8102}{0.0028}
& \meanstd{0.7982}{0.0052}
& \meanstd{1.4504}{0.0084}
& \meanstd{1.1479}{0.0070}
& \meanstd{1.9773}{0.0115} \\

& PTL
& \meanstd{0.8182}{0.0019}
& \meanstd{0.8072}{0.0028}
& \meanstd{1.4246}{0.0036}
& \meanstd{1.1325}{0.0052}
& \meanstd{1.9422}{0.0049} \\

& MPH
& \bestmeanstd{0.8290}{0.0023}
& \bestmeanstd{0.8170}{0.0028}
& \bestmeanstd{1.3895}{0.0075}
& \bestmeanstd{1.0994}{0.0063}
& \bestmeanstd{1.8943}{0.0103} \\

& MPTL
& \meanstd{0.8262}{0.0010}
& \meanstd{0.8141}{0.0023}
& \meanstd{1.3915}{0.0029}
& \meanstd{1.1021}{0.0025}
& \meanstd{1.8970}{0.0039} \\
\midrule

CASF-2013 & PH
& \meanstd{0.7653}{0.0032}
& \meanstd{0.7598}{0.0036}
& \meanstd{1.5303}{0.0067}
& \meanstd{1.2686}{0.0067}
& \meanstd{2.0863}{0.0091} \\

& PTL
& \meanstd{0.7695}{0.0032}
& \meanstd{0.7638}{0.0042}
& \meanstd{1.5143}{0.0058}
& \meanstd{1.2528}{0.0059}
& \meanstd{2.0644}{0.0079} \\

& MPH
& \meanstd{0.7796}{0.0022}
& \meanstd{0.7748}{0.0039}
& \meanstd{1.4781}{0.0046}
& \meanstd{1.2314}{0.0044}
& \meanstd{2.0150}{0.0062} \\

& MPTL
& \bestmeanstd{0.7877}{0.0023}
& \bestmeanstd{0.7818}{0.0032}
& \bestmeanstd{1.4612}{0.0052}
& \bestmeanstd{1.2186}{0.0051}
& \bestmeanstd{1.9920}{0.0071} \\
\midrule

CASF-2016 & PH
& \meanstd{0.8079}{0.0014}
& \meanstd{0.7913}{0.0024}
& \meanstd{1.3488}{0.0031}
& \meanstd{1.0570}{0.0040}
& \meanstd{1.8389}{0.0042} \\

& PTL
& \meanstd{0.8128}{0.0017}
& \meanstd{0.7992}{0.0028}
& \meanstd{1.3339}{0.0043}
& \meanstd{1.0459}{0.0045}
& \meanstd{1.8186}{0.0059} \\

& MPH
& \meanstd{0.8326}{0.0012}
& \meanstd{0.8232}{0.0016}
& \meanstd{1.2819}{0.0027}
& \meanstd{1.0013}{0.0028}
& \meanstd{1.7476}{0.0037} \\

& MPTL
& \bestmeanstd{0.8335}{0.0012}
& \bestmeanstd{0.8261}{0.0018}
& \bestmeanstd{1.2769}{0.0030}
& \bestmeanstd{1.0011}{0.0030}
& \bestmeanstd{1.7408}{0.0041} \\

\bottomrule
\end{tabular}%
}
\end{table}

\begin{figure}[!t]
  \centering

  \begin{subfigure}{\linewidth}
    \centering
    \includegraphics[width=\linewidth]
      {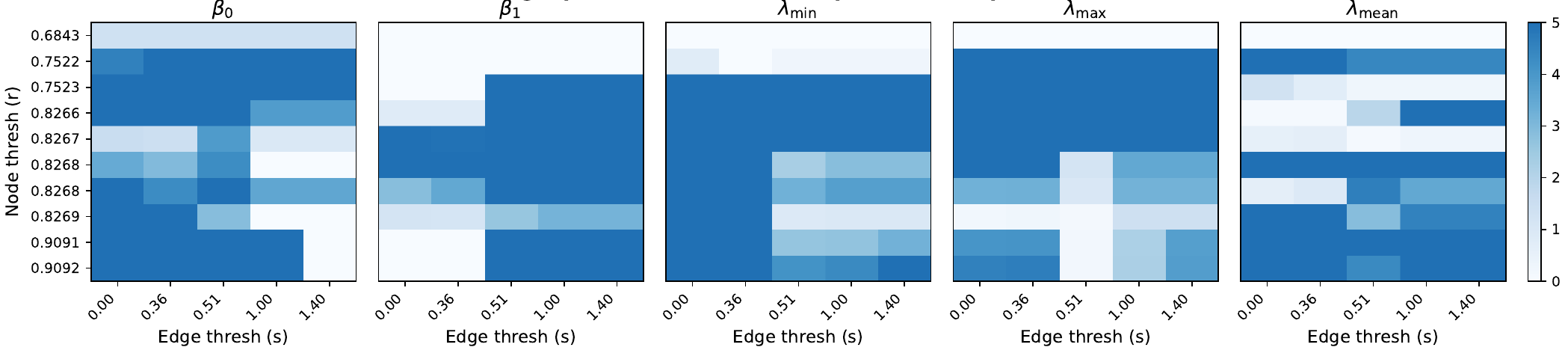}
    \caption{BACE }
    \label{fig:bace_significance}
  \end{subfigure}

  \par\medskip

  \begin{subfigure}{\linewidth}
    \centering
    \includegraphics[width=\linewidth]
      {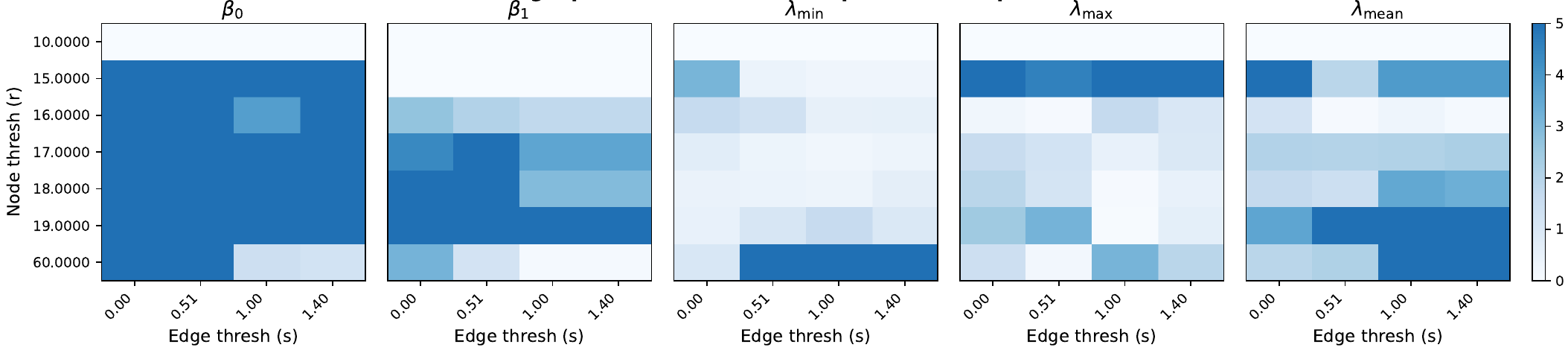}
    \caption{BBBP }
    \label{fig:bbbp_significance}
  \end{subfigure}

  \caption{Feature-wise class-association maps for the
    BACE and BBBP training sets. Each cell displays
    $-\log_{10}(p)$ from a Welch $t$-test comparing
    feature values between the two target classes
    at a bifiltration threshold pair.
    Columns correspond to harmonic features
    ($\beta_0$, $\beta_1$) and non-harmonic spectral
    features ($\lambda_{\min}$, $\lambda_{\max}$,
    $\lambda_{\mathrm{mean}}$).
    Darker cells indicate smaller $p$-values.}
  \label{fig:feature_significance}
\end{figure}

\paragraph{Feature Discriminability Analysis}
Figures~\ref{fig:bace_significance}
and~\ref{fig:bbbp_significance} presents the statistical significance map
of MPTL features for the BACE and BBBP training
sets, respectively.
Each cell displays $-\log_{10}(p)$ from a Welch
$t$-test comparing the two classes at a bifiltration
threshold pair $(r_i,s_j)$.

On BACE, both harmonic and non-harmonic features exhibit class differences across substantial regions
of the filtration grid. These observations are consistent with the predictive
benefit of adding spectral descriptors: MPTL improves
ROC-AUC from 81.62\% for MPH to 83.98\%.
On BBBP, harmonic features, particularly $\beta_0$,
already exhibit class associations across broad grid
regions, while the associations in the non-harmonic
channels vary across the grid.
Together with the strong performance of MPH, this
suggests that harmonic descriptors already capture
substantial information relevant to BBBP classification.
The additional spectral descriptors may overlap with
this information and offer limited incremental benefit
under the chosen predictor configuration.

\begin{figure}[t]
    \centering
    \includegraphics[width=\linewidth]{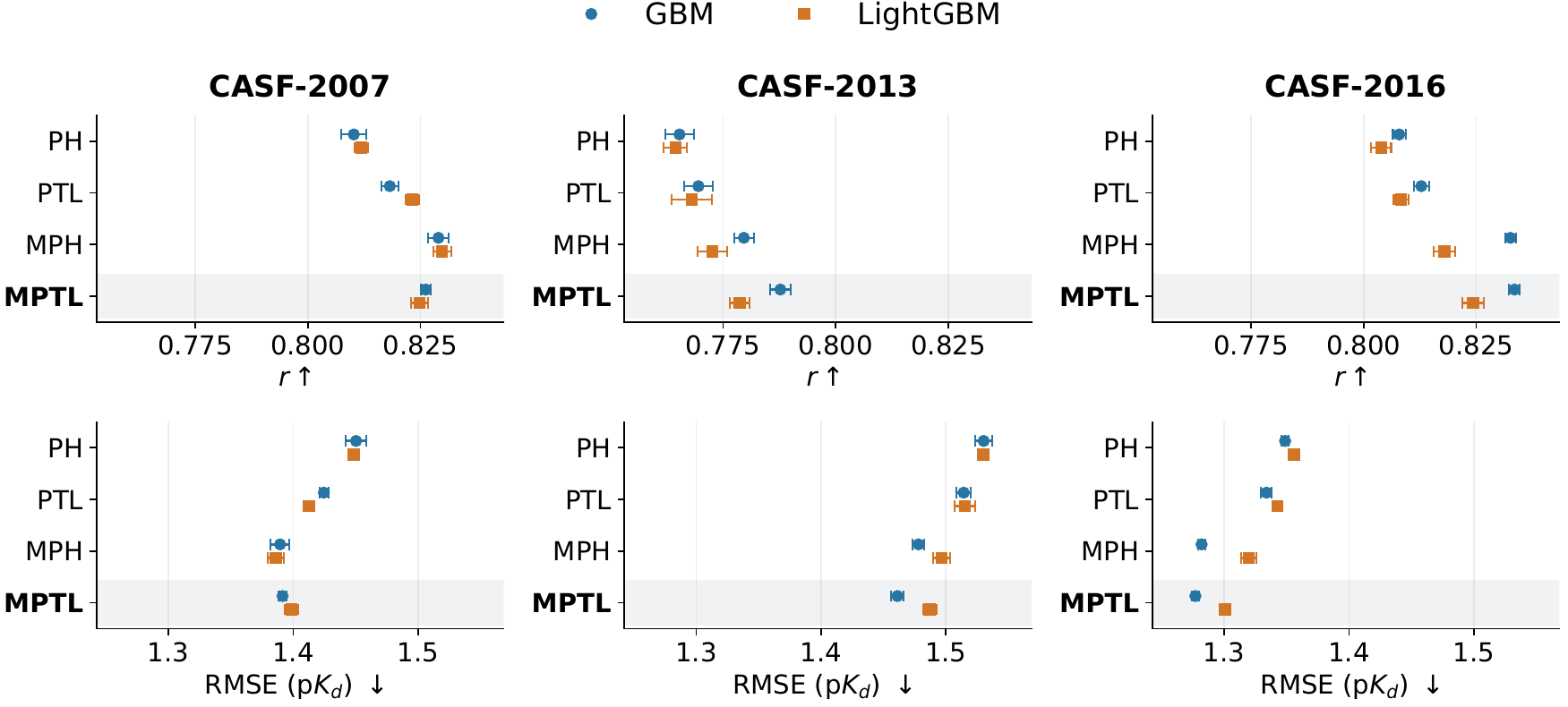}
    \caption{Comparison of PH, PTL, MPH, and MPTL fingerprints
    using GBM and LightGBM on the CASF benchmarks.
    The top row shows Pearson correlation ($r$; higher is better),
    and the bottom row shows RMSE in pKd units (lower is better).
    Markers indicate means across 10 random seeds, and error bars
    represent one standard deviation. Shaded rows highlight MPTL.}
    \label{fig:casf_model_comparison}
\end{figure}

\paragraph{Effect of the Downstream Predictor}
Figure~\ref{fig:casf_model_comparison} compares PH, PTL,
MPH, and MPTL fingerprints using GBM and LightGBM to
examine the influence of the downstream predictor.
Both regressors  operate
on the extracted fingerprints.
Although the absolute scores vary between predictors,
the ordering of the representations remains consistent
for both Pearson correlation and RMSE.
MPTL achieves the highest correlation and lowest RMSE
on CASF-2013 and CASF-2016 with both regressors, while
MPH performs best on CASF-2007.
Furthermore, MPTL consistently improves over PH and PTL
under both predictors. These results
support the predictive utility of the MPTL Laplacian
features and
demonstrate that their benefits can be obtained without
a specialized deep-learning architecture.

\section{Conclusion}\label{sec:conclusion}

We introduced MPTL, a multiparameter Laplacian framework
for prediction tasks relevant to drug discovery. By jointly
varying node and edge filtration thresholds, the framework
captures complementary chemical and structural attributes.
At each sampled bifiltration grid point, harmonic and
non-harmonic Laplacian features combine information about
connected components and cycles with additional spectral
characteristics. The resulting fingerprints support
molecular property classification and protein--ligand
binding-affinity prediction. We also established local
invariance of the sampled features for unweighted operators
on a fixed graph and grid under perturbations smaller than
the margin separating filtration values from their
corresponding thresholds.

Experiments on three CASF benchmarks and six OGB
classification datasets demonstrate competitive performance
with relatively simple downstream models. In comparisons
with the selected external baselines, MPTL achieves the
highest mean ROC-AUC on three of the six OGB datasets,
the lowest average rank, and the lowest average deviation
from the best result per dataset. Comparisons among PH,
PTL, MPH, and MPTL show consistent benefits from incorporating
an additional filtration parameter. Non-harmonic features
provide further gains on most datasets. Together, these
findings demonstrate the value of combining multiparameter
filtrations with Laplacian spectral information for
prediction tasks in drug discovery using conventional
downstream models. Future work will investigate
task-adaptive filtration selection, and feature selection
to reduce redundancy.

\section*{Acknowledgments}

This work was supported in part by NIH Grant R01AI164266 and the Georgia Research Alliance.

\section*{Data and Code Availability}
The source code for the MPTL framework is available at
\url{https://github.com/joshem163/MPTL}.
The CASF-2007, CASF-2013, and CASF-2016 benchmarks
can be obtained from PDBbind+ at
\url{https://www.pdbbind-plus.org.cn/casf}.
The OGB molecular graph datasets and their official
training, validation, and test splits are available
through the Open Graph Benchmark at
\url{https://ogb.stanford.edu/docs/graphprop/}.
\section*{Declaration of AI Use}
During the preparation of this work, the authors used
generative AI tools for coding assistance and to improve
the clarity, grammar, and readability of the manuscript.
The authors take full responsibility for the code,
analyses, results, and final content of the manuscript.

\bibliographystyle{alpha}
\bibliography{references}

\appendix

\section{Dataset Details and Evaluation Protocol}
\label{app:dataset_details}

\subsection{OGB Molecular Classification Datasets}
\label{app:ogb_datasets}

We use the OGB versions of Six molecular classification
datasets originating from MoleculeNet
~\citep{hu2020open,wu2018moleculenet}.
Predictive performance can vary substantially with dataset
processing and the choice of training, validation, and
test splits. We therefore adopt the predefined OGB
scaffold-based splits to provide a consistent evaluation
protocol for comparison with baselines using the same splits.
Scaffold splitting groups molecules according to their
core two-dimensional structural frameworks, allowing
evaluation on compounds with scaffolds distinct from
those observed during training.

Each sample is an attributed molecular graph constructed
from a SMILES representation using RDKit.
Vertices represent atoms, and edges represent chemical
bonds. OGB provides nine categorical atom features encoding
atomic number, chirality, total degree, formal charge,
hydrogen count, number of radical electrons, hybridization,
aromaticity, and ring membership.
The three bond features encode bond type, stereochemistry,
and conjugation. Bond types distinguish single, double,
triple, and aromatic bonds.
These representations describe molecular connectivity
and chemical attributes without requiring three-dimensional
atomic coordinates.
We use the OGB-supplied molecular graphs without additional
chemical preprocessing. All sample counts below refer
to the OGB versions of the datasets.

\paragraph{SIDER} (\texttt{ogbg-molsider}) contains 1,427 molecular
graphs with 27 binary targets.
It originates from the Side Effect Resource, which
associates marketed drugs with reported adverse drug
reactions. The benchmark groups these reactions into
27 system organ classes following the Medical Dictionary
for Regulatory Activities (MedDRA).
The task is to predict the side-effect categories
associated with a drug from its chemical structure.
A compound may be associated with multiple categories,
making this a multitask binary classification problem.

\paragraph{ClinTox}(\texttt{ogbg-molclintox}) contains 1,477 molecular
graphs with two binary targets: clinical-trial toxicity
and U.S. Food and Drug Administration (FDA) approval status.
The underlying collection includes approved drugs and
compounds that failed clinical trials for toxicity-related
reasons.
The task is to predict these two clinical endpoints
from each compound's molecular graph, evaluating
representations for compound-level safety and
drug-development outcomes.

\paragraph{BACE}(\texttt{ogbg-molbace}) contains 1,513 molecular graphs
with one binary target indicating activity against human
$\beta$-secretase~1 (BACE-1).
The underlying collection includes experimentally measured
inhibitory activities, while the OGB benchmark uses
active/inactive classification labels.
The task is to predict inhibitory activity from the
compound's chemical structure, using its molecular graph
without requiring protein--ligand complex coordinates.

\paragraph{BBBP}(\texttt{ogbg-molbbbp}) contains 2,039 molecular graphs
with one binary target indicating blood--brain barrier
permeability.
The task is to classify compounds as permeable or
non-permeable from their chemical structures.
This benchmark evaluates molecular representations for
a transport property relevant to the development of
compounds intended to act within the central nervous system.

\paragraph{ToxCast}(\texttt{ogbg-moltoxcast}) contains 8,576 molecular
graphs with 617 binary assay targets.
It originates from a high-throughput screening program
that measures chemical activity across diverse biological
targets and cellular responses.
Each target indicates whether a compound is active
in a particular assay.
The task is to predict a compound's assay-activity profile
from its molecular structure.
The large number of endpoints evaluates whether a shared
representation can support predictions across heterogeneous
biological assays.

\paragraph{Tox21}(\texttt{ogbg-moltox21}) contains 7,831 molecular
graphs with 12 binary assay targets from the
Toxicology in the 21st Century initiative.
The endpoints cover nuclear-receptor-related activity
and cellular stress-response pathways.
Examples include androgen and estrogen receptor activity,
antioxidant-response signaling, mitochondrial membrane
potential, and p53-related responses.
The task is to predict activity across these endpoints
from each compound's chemical structure, providing
a multitask benchmark for toxicity-related bioactivity
prediction.


For all Six datasets, we use the official OGB training,
validation, and test indices and  ROC-AUC as the evaluation
metric. For multitask datasets, the OGB evaluator excludes
missing labels and averages ROC-AUC across tasks containing
both positive and negative labeled examples in the
evaluated split.

\subsection{CASF Binding-Affinity Benchmarks}
\label{app:casf_datasets}

We evaluate protein--ligand binding-affinity prediction
using the CASF-2007, CASF-2013, and CASF-2016 benchmarks
derived from PDBbind
~\citep{cheng2009comparative,li2014comparative,su2019comparative}.
Each sample consists of an experimentally determined
three-dimensional protein--ligand complex and an associated
binding-affinity measurement.
The structures provide atomic coordinates and chemical
identities for both the protein and its bound ligand,
describing the spatial arrangement of the ligand within
its binding environment.

The learning task is supervised regression: given the
structure of a protein--ligand complex, the model predicts
its experimental binding affinity.
The targets are expressed on a negative logarithmic
$pK$ scale, corresponding to $pK_d$ or $pK_i$ depending
on the reported binding constant.
Larger values indicate stronger binding.
Our evaluation follows the scoring-power setting,
using the supplied experimental binding poses. For each benchmark, we use the corresponding PDBbind
refined set for training after excluding the core-set
test complexes.nThe core set is reserved for testing, ensuring that
the same complex does not appear in both partitions.
The sample counts below describe the collections used
in our experiments.

\paragraph{CASF-2007.}
CASF-2007 contains a core test set of 195 protein--ligand
complexes organized into 65 protein clusters, with three
complexes per cluster~\citep{cheng2009comparative}.
The complexes were selected through systematic
nonredundant sampling of PDBbind, considering both
crystal-structure quality and the reliability of
experimental binding measurements.
The collection includes diverse protein targets and
bound ligands, providing a benchmark for predicting
affinities across different binding environments.
Our experiments use 1,105 refined-set training complexes
and 195 core-set test complexes, giving 1,300 complexes
in total.

\paragraph{CASF-2013.}
CASF-2013 provides an updated core collection of 195
protein--ligand complexes from 65 protein clusters,
again with three representative complexes per cluster
~\citep{li2014comparative}.
Its construction considers structural quality and
binding-data reliability, with protein-sequence-based
clustering used to control sample redundancy.
The selected complexes cover a broad range of ligand
structures and experimental binding affinities.
Our experimental collection contains 2,763 refined-set
training complexes and 195 core-set test complexes,
giving 2,958 complexes in total.

\paragraph{CASF-2016.}
CASF-2016 expands the core benchmark to 285 protein--ligand
complexes organized into 57 protein clusters, with five
complexes per cluster~\citep{su2019comparative}.
Each complex has a high-quality crystal structure and
a reliable experimental binding-affinity measurement.
The increased number of complexes per cluster provides
additional examples of ligands binding to related
protein targets, while the complete collection supports
evaluation across varied protein--ligand environments.
Our experiments use 3,772 refined-set training complexes
and 285 core-set test complexes, giving 4,057 complexes
in total.

For all three benchmarks, we evaluate predictions using
Pearson correlation, Spearman correlation, RMSE, and MAE.
Results are reported as mean $\pm$ standard deviation
over ten runs with different random seeds.

\section{Detailed Implementation: CASF Experiments}
\label{app:impl_casf}

\subsection{Structure Preprocessing}

Protein heavy atoms are read from PDB \texttt{ATOM} records; water molecules and \texttt{HETATM} records
are excluded.
Ligand coordinates are read from MOL2 (preferred) with SDF as a fallback.
Hydrogen atoms are excluded throughout.
Coordinates are retained in their original Angstrom values without
geometry optimisation or perturbation.

\subsection{Element-Specific Graph Construction}

Following~\citep{cang2018integration}, for each complex and each ordered element pair
$(a,b)$ with $a\in\{\mathrm{C,N,O,S}\}$ (protein) and
$b\in\{\mathrm{C,N,O,S,P,F,Cl,Br,I}\}$ (ligand), we construct a bipartite
interaction graph $G^{a,b}$.
The protein vertex set is
\begin{equation}
  P^{a,b} = \bigl\{u \in P^{a} :
    \min_{v\in L^{b}}\|x_u - x_v\|_2 \leq 12\,\text{\AA}\bigr\},
  \label{eq:protein_selection}
\end{equation}
and the ligand vertex set is $L^{b}$ (all ligand atoms of element $b$).
Vertices from the two molecules are distinguished even when $a=b$.
Only cross-molecule edges are permitted; no intra-molecule edges are
included.

\subsubsection*{Edge Weights and Node Filtration}

Each edge $(u,v)$ with $u\in P^{a,b}$, $v\in L^{b}$ is assigned an
interaction weight using the truncated Lorentz kernel
(Equation~\ref{eq:lorentz}) with $\tau=1$, $\nu=3$, and a cutoff of
12~\AA.
The van der Waals radii used are listed in Table~\ref{tab:vdw}.
The weighted degree of vertex $v$ is
\begin{equation}
  q(v) = \sum_{u\,\in\,\text{opposite molecule}} w_{uv}.
  \label{eq:weighted_degree}
\end{equation}
This quantity is computed once per graph and held fixed throughout the
bifiltration --- it is not recomputed when filtration thresholds change.
Strongly interacting atoms (high $q$) therefore enter the bifiltration
first under the descending degree threshold.

\begin{table}[h]
\centering
\caption{Configured van der Waals radii (\AA).}
\label{tab:vdw}
\begin{tabular}{lcccccccccc}
\hline
Element & C & N & O & S & P & F & Cl & Br & I \\
\hline
Radius  & 1.70 & 1.55 & 1.52 & 1.80 & 1.80 & 1.47 & 1.75 & 1.85 & 1.98 \\
\hline
\end{tabular}
\end{table}

\subsection{Bifiltration Grid}

The two-parameter filtration is defined by a distance parameter $r$ and a
degree threshold $t$.
At grid cell $(i,j)$, the active subgraph $G^{a,b}(r_i,t_j)$ admits
vertices with $q(v)\geq t_j$ and cross-edges with $d_{uv}\leq r_i$ whose
both endpoints are admitted.

\paragraph{Distance axis.}
Twelve evenly-spaced thresholds are used:
\begin{equation}
  r_i = \frac{12\,i}{11}\,\text{\AA}, \quad i = 0,1,\ldots,11.
  \label{eq:dist_axis}
\end{equation}

\paragraph{Degree axis.}
For each element pair $(a,b)$, the degree thresholds are computed by
quantile sampling of the weighted degrees of \emph{all training-set
vertices} of that pair:
\begin{equation}
  t_j = Q\!\left(1 - \frac{j}{11}\right),
  \quad j = 0,1,\ldots,11,
  \label{eq:deg_axis}
\end{equation}
where $Q(\cdot)$ denotes the empirical quantile over all vertices of
element pair $(a,b)$ across all training complexes.
The final threshold is explicitly set to $t_{11}=0$ to ensure all vertices
are admitted in the last column.
Axes are fitted on training vertices only and applied without modification
to test complexes, preventing leakage of test information.

\subsection{Spectral Feature Extraction}
\label{app:spectral}

For each active subgraph $G^{a,b}(r_i,t_j)$ we compute two Laplacians.

\paragraph{Dimension-0 Laplacian ($L_0$).}
The standard combinatorial graph Laplacian:
\begin{equation}
  L_0 = D - A,
  \label{eq:L0}
\end{equation}
where $D$ is the diagonal degree matrix and $A$ is the adjacency matrix.
$L_0$ is an $n_V\!\times\!n_V$ matrix.

\paragraph{Dimension-1 Laplacian ($L_1$).}
The combinatorial 1-Laplacian is an $n_E\!\times\!n_E$ matrix:
\begin{equation}
  L_1 = B_1^\top B_1 + B_2 B_2^\top,
  \label{eq:L1}
\end{equation}
where $B_1\in\mathbb{R}^{n_V\times n_E}$ is the oriented edge-boundary
operator and
$B_2\in\mathbb{R}^{n_E\times n_T}$ is the triangle-boundary operator.
Because the interaction graphs are bipartite, no triangles exist
($B_2=\mathbf{0}$) and $L_1 = B_1^\top B_1$ (lower Laplacian only).
Cycles therefore cannot be filled and $\beta_1$ is non-decreasing along
each filtration direction, consistent with the bipartite topology.

\paragraph{Spectral features.}
By the discrete Hodge decomposition theorem,
$\dim\ker(L_k) = \beta_k$ for $k\in\{0,1\}$.
We extract two classes of spectral features from each Laplacian:

\begin{itemize}
  \item \textbf{Harmonic spectra}: the multiplicity of zero eigenvalues,
    equal to $\beta_k$ (connected components for $k=0$; independent cycles
    for $k=1$).
  \item \textbf{Non-harmonic spectra}: the minimum, maximum, and mean of
    the strictly positive eigenvalues, capturing the geometric and
    connectivity properties of the simplicial complex beyond its topology.
\end{itemize}

This yields $2 + 6 = 8$ spectral channels per grid cell
(2~harmonic~+~6~non-harmonic), giving
$36 \times 8 \times 12 \times 12 = 41{,}472$ multi-parameter
spectral features per complex.

\subsection{Additional Features}

For the CASF experiments, we augment the
Laplacian representation with additional persistence descriptors followed by
~\citep{cang2018integration}.
These descriptors summarize the local binding environment
and changes in its topological organization upon
including the ligand.

For each feature group, we compute summaries for a local
protein neighborhood $P$ and the corresponding local
complex $C=P\cup L$, where $L$ denotes the selected ligand
atoms. We include three summary vectors:
$S(P)$, $S(C)$, and $S(C)-S(P)$.
The third vector measures the difference between the
complex and protein summaries.

\begin{itemize}
    \item \textbf{Local all-heavy-atom kernel summaries.}
    We select protein heavy atoms within $6$~\AA{} of
    any ligand heavy atom and combine them with the
    ligand heavy atoms to construct the local complex.
    We compute Vietoris--Rips persistence using three
    Lorentz-kernel dissimilarities with
    $\tau\in\{0.5,1,2\}$ and $\nu=3$.
    For each kernel and each homological dimension
    $q\in\{0,1,2\}$, we calculate the sum of birth values
    and the sum of lifetimes of finite persistence
    intervals.

    \item \textbf{All-heavy-atom alpha-complex summaries.}
    We construct alpha complexes using ligand heavy atoms
    and protein heavy atoms within $9$~\AA{} of the ligand.
    For $H_1$ and $H_2$, finite persistence intervals are
    grouped according to their birth radii using six bins
    with boundaries
    $(0,2,3,4,5,6,9)$~\AA.
    Within each bin, we sum the lifetimes of the
    corresponding intervals.

    \item \textbf{Carbon-only alpha-complex summaries}
    We repeat the alpha-complex construction using only
    carbon atoms from the protein and ligand, applying
    the same $9$~\AA{} neighborhood cutoff and birth-bin
    boundaries to the selected atom groups.
\end{itemize}

\subsection{Regression Model and Evaluation}

A gradient-boosted regression tree  is trained with the hyperparameters in
Table~\ref{tab:gbm}.
The experiment is repeated for 10 independent random seeds (seeds 0--9);
all seeds share identical features and the same train/test split.
We report Pearson correlation coefficient~$r$, Spearman correlation
$\rho$, RMSE, and MAE on the 195-complex core set, as mean $\pm$ population
standard deviation across seeds.

\begin{table}[h]
\centering
\caption{Gradient-boosted tree hyperparameters.}
\label{tab:gbm}
\begin{tabular}{lc}
\hline
Hyperparameter & Value \\
\hline
Number of estimators     & 20{,}000 \\
Learning rate            & 0.001 \\
Maximum tree depth       & 8 \\
Minimum samples to split & 6 \\
Loss function            & Squared error \\
Row subsampling fraction & 0.7 \\
Column subsampling       & $\sqrt{d}$ per split \\
\hline
\end{tabular}
\end{table}

\section{Detailed Implementation: OGB Experiments}
\label{app:impl_ogb}

\subsection{Datasets and Splits}

We use Six datasets from the Open Graph Benchmark
(OGB)~\citep{hu2020open}: ogbg-molbace (1{,}513 graphs, 1 task),
ogbg-molbbbp (2{,}039, 1 task), ogbg-molclintox (1{,}477, 2 tasks),
ogbg-molsider (1{,}427, 27 tasks), ogbg-moltox21 (7{,}831, 12 tasks),
ogbg-moltoxcast (8{,}576, 617 tasks), and ogbg-molhiv (41{,}127,
1~task).
All datasets use the scaffold-based train/validation/test splits provided
by OGB, which stratify molecules by chemical scaffold to simulate
generalisation to structurally novel compounds.
The evaluation metric is ROC-AUC.
Multi-task datasets contain missing (NaN) labels; following OGB
convention, the loss is computed only over labelled entries per task.

\subsection{Graph Representation}

Each molecule is represented as a general undirected graph $G=(V,E)$.
Nodes correspond to heavy atoms and edges to chemical bonds.
Node features follow the OGB convention: a 9-dimensional integer vector
encoding atomic number, chirality type, degree, formal charge, hydrogen
count, radical electrons, hybridisation, aromaticity, and ring
membership.
Unlike the CASF protein--ligand graphs, OGB molecular graphs are not
bipartite and may contain triangles; the full combinatorial Laplacian
$L_1 = B_1^\top B_1 + B_2 B_2^\top$ is therefore used.

\subsection{Node Filtration Functions}

We use two node filtration functions: an attribute-based
feature sum and the heat kernel signature (HKS), with
the choice specified separately for each dataset.
For BBBP, ClinTox, Tox21, ToxCast, and HIV, we use
the feature-sum filtration. Each atom has a
nine-dimensional feature vector, and
the sum of its components defines the scalar
filtration value, $f_1(v)$.
For BACE and SIDER, we use HKS, defined as
\begin{equation}
  f_1(v) = \bigl(e^{-tL_0}\bigr)_{vv}
          = \sum_k \phi_k(v)^2 e^{-t\lambda_k},
  \qquad t=0.1,
  \label{eq:hks}
\end{equation}
where $L_0$ is the graph Laplacian of the molecular
graph, and $\lambda_k$ and $\phi_k$ are its eigenvalues
and corresponding orthonormal eigenvectors.
The value $f_1(v)$ measures the heat remaining at
vertex $v$ at time $t$ after a unit amount of heat
is initially placed at that vertex.
HKS therefore characterizes atoms through their
diffusion-based structural environments.
It can reflect connectivity differences associated
with rings, branches, and chains, providing a
structure-based ordering of atoms.
We use this filtration on BACE and SIDER to incorporate
such structural information into the node filtration.

\subsection{Edge Filtration}

The second filtration parameter is the absolute Pauling
electronegativity difference between bonded atoms:
\begin{equation}
  f_2(u,v) = \bigl|\chi_u - \chi_v\bigr|,
  \label{eq:en_diff}
\end{equation}
where $\chi_u$ denotes the Pauling electronegativity of the element of
atom $u$ (Table~\ref{tab:en}).
This filtration is applied as a sublevel filtration on edges (bonds
enter in order of increasing polarity).
Nonpolar bonds (C--C, $\Delta\chi\approx 0$) enter first; highly polar
bonds (C--F, $\Delta\chi=1.43$) enter last.
The edge filtration is always sublevel, regardless of the node
filtration direction.

\begin{table}[ht]
\centering
\caption{Pauling electronegativity values used for the edge filtration.}
\label{tab:en}
\begin{tabular}{lcccccccccccccc}
\hline
Element & H & B & C & N & O & F & Si & P & S & Cl & Se & Br & Te & I \\
\hline
$\chi$  & 2.20 & 2.04 & 2.55 & 3.04 & 3.44 & 3.98 & 1.90 & 2.19
        & 2.58 & 3.16 & 2.55 & 2.96 & 2.10 & 2.66 \\
\hline
\end{tabular}
\end{table}

\subsection{Filtration Grid and Threshold Fitting}

Ten node thresholds are computed using empirical quantiles
over the entire dataset:
\begin{equation}
  r_i = Q\!\left(\frac{i}{9}\right),
  \qquad i=0,\ldots,9,
  \label{eq:ogb_node_thresh}
\end{equation}
where $Q(\cdot)$ is the empirical quantile function
of all node filtration values in the dataset.
Similarly, ten edge thresholds are computed from
the empirical quantiles of the absolute electronegativity
differences between bonded atom pairs across the dataset.

For all datasets except BACE, we use
both sublevel ($f_1(v)\leq r$) and superlevel
($f_1(v)\geq r$) node filtrations.
The node thresholds are traversed in increasing order
for the sublevel filtration and in decreasing order
for the superlevel filtration.
These complementary orderings characterize changes
in graph topology as atoms with lower or higher
filtration values are progressively included.
The edge filtration always uses sublevel sets.

\subsection{Spectral Feature Extraction}
\label{app:spectral_ogb}

For each molecular graph, we use ten node filtration
thresholds and ten edge filtration thresholds to construct
a nominal $10\times10$ bifiltration grid.
Depending on the distribution of filtration values,
repeated quantiles may produce fewer than ten distinct
thresholds along either axis.
At each grid cell $(i,j)$, we construct a simplicial
complex from the active subgraph and compute the
corresponding Laplacians $L_k$, $k\in\{0,1\}$.
For each Laplacian, we extract the following features:
\begin{itemize}
  \item \textbf{Harmonic feature}: the zero-eigenvalue
    multiplicity $\beta_k=\dim\ker(L_k)$, which equals
    the $k$th Betti number by the discrete Hodge theorem.
  \item \textbf{Non-harmonic spectral features}: the
    minimum $\lambda_{\min}$, maximum $\lambda_{\max}$,
    and mean $\lambda_{\mathrm{mean}}$ of the strictly
    positive eigenvalues.
\end{itemize}
Combining the features from $L_0$ and $L_1$ yields
two harmonic channels and six non-harmonic channels,
giving $2+6=8$ channels per grid cell for each
filtration direction.

\subsection{Model Architecture and Training}
\label{app:ogb_model}

An MLP with $3$ hidden layers, hidden dimension 256, batch
normalisation, ReLU activations, and dropout $p=0.5$ is used for all
modes and datasets.
All models are trained with the Adam optimiser with a learning rate $10^{-3}$ for 500~epochs with batch size 32.
Binary cross-entropy with logits is used, computed only over non-missing labels.
The epoch with the highest validation ROC-AUC is selected for
test evaluation.
However, for datasets with severe class imbalance or noisy multi-task
labels, the validation AUC can exhibit an early transient peak before
the model has learned the genuine signal.
In the first few epochs the model predicts close to a constant output
(the majority class), which can accidentally yield a spuriously high AUC
on a small validation set before any discriminative decision boundary
has formed.
To avoid selecting this uninformative early peak, we apply a warmup
period of $W$~epochs during which validation performance is not tracked;
the best-validation epoch is identified only from epoch $W\!+\!1$ onward.
 we set
$W=200$ (40\% of 500~epochs) for all OGB datasets. Results are reported as mean~$\pm$~standard deviation of ROC-AUC
over five independent random seeds (42--46).




\end{document}